\documentclass[letterpaper]{article} 
\usepackage{aaai2027}  
\usepackage[hyphens]{url}  
\usepackage{graphicx} 
\usepackage{natbib}  
\usepackage{caption} 
\usepackage{algorithm}
\usepackage{algorithmic}

\usepackage{newfloat}
\usepackage{listings}
\DeclareCaptionStyle{ruled}{labelfont=normalfont,labelsep=colon,strut=off} 
\floatstyle{ruled}
\newfloat{listing}{tb}{lst}{}
\floatname{listing}{Listing}

\usepackage{booktabs}

\title{HoSAFC: Adaptive Structure-Attribute Fusion with Cut-Guided Learning for Attributed Bipartite Graph Clustering(Full paper)}  

\author {
    Xiaoya Kuang\textsuperscript{\rm 1},
    Longlong Lin\textsuperscript{\rm 1}\corresponding,
    Ruikun Luo\textsuperscript{\rm 2},
   Ya Li\textsuperscript{\rm 1},
   Tao Jia\textsuperscript{\rm 1,\rm 3} \corresponding
}
\affiliations {
    \textsuperscript{\rm 1} Southwest University, Chongqing, China\\
    \textsuperscript{\rm 2}Huazhong University of Science and Technology, Wuhan, China\\
    \textsuperscript{\rm 3} College of Computer and Information Science, Chongqing Normal University\\
    kxy19792006@email.swu.edu.cn, longlonglin@swu.edu.cn, rkluo@hust.edu.cn, crystal@swu.edu.cn, tjia@swu.edu.cn
}

\usepackage{amssymb}
\newcommand{\ourname}{\textit{HoSAFC}}
\newcommand{\stitle}[1]{\vspace{1ex} \noindent{\bf #1}}

\usepackage{bbding} 
\usepackage{bm}
\usepackage{amsmath}

\usepackage{graphicx}
\usepackage{float}
\usepackage{adjustbox}
\usepackage{dblfloatfix}
\usepackage{placeins}

\usepackage{subfigure}
\usepackage{multirow}
\usepackage{makecell}
\usepackage{array}
\usepackage{multicol}
\usepackage{booktabs} 

\usepackage{graphicx}
\usepackage{pifont}
\usepackage{xcolor}

\usepackage{amsthm}
\theoremstyle{definition}

\usepackage[table]{xcolor}

\definecolor{rankone}{RGB}{176,174,255}
\definecolor{ranktwo}{RGB}{205,204,255}
\definecolor{rankthree}{RGB}{235,234,255}

\newcommand{\rI}[1]{\cellcolor{rankone}#1}
\newcommand{\rII}[1]{\cellcolor{ranktwo}#1}
\newcommand{\rIII}[1]{\cellcolor{rankthree}#1}

\begin{document}

\maketitle


\begin{abstract}
Attributed bipartite graph clustering aims to partition target-side nodes into disjoint clusters by jointly exploiting cross-type interactions and node attributes. Although learning-based methods achieve success, they still either separate representation learning from clustering or transform the bipartite graph into a unipartite target graph, which may obscure bipartite-specific interaction patterns and have sub-optimal empirical performance. To overcome these limitations, we propose HoSAFC, a cut-guided attributed bipartite graph clustering framework with adaptive structure-attribute fusion. Instead of directly collapsing the bipartite graph into a dense unipartite graph, HoSAFC induces complementary topology-aware and attribute-aware higher-order target-side relations from the original bipartite interactions and target-side attributes. Then, it adopts two dedicated branches to encode structural and attribute information separately, followed by a node-wise adaptive fusion mechanism that combines the two views according to node-specific evidence. Finally, HoSAFC introduces a reliability-weighted higher-order cut objective to promote compact intra-cluster association and clear inter-cluster separation over induced target-side relations, thereby providing explicit guidance for cluster formation during optimization. Extensive experiments on five real-world attributed bipartite graphs show that HoSAFC consistently outperforms thirteen representative competitors. 
\end{abstract}

\begin{links}
\link{Code}{https://github.com/swu-graph-lab/HoSAFC}
\end{links}

\section{Introduction}
\label{sec:introduction}

Bipartite graphs provide a natural representation for relational data
involving two different types of entities, such as customers and
products, authors and papers, and documents and words. In contrast to
homogeneous unipartite graphs, bipartite graphs contain interactions only
across different node types. Due to this distinct structural property and
wide applicability, bipartite graph mining has become an important
machine learning task ~\cite{wang2024bipartite}. Among these tasks,
attributed bipartite graph clustering focuses on partitioning
target-side nodes into several disjoint clusters, where nodes assigned
to the same cluster are expected to exhibit consistent interaction
behaviors and similar attribute semantics
\cite{bothorel2015clustering}. This problem is closely
related to numerous applications, including recommendation systems,
fraud detection, and information retrieval~\cite{bothorel2015clustering,yang2024tpo,li2025jetbgc}.

Existing attributed bipartite graph clustering methods can be roughly
categorized into optimization-based and learning-based approaches.
Optimization-based methods usually define explicit clustering criteria
based on handcrafted matrix factorization or graph cut
~\cite{kim2022abc,DBLP:conf/kdd/DhillonMM03,
yang2024tpo,li2025jetbgc}.
These methods are often interpretable and can encode specific bipartite
interaction patterns. However, their similarity construction and
optimization objectives are typically predetermined, which limits their
flexibility and leads to sub-optimal empirical performance.
In contrast, learning-based methods improve flexibility by learning node
representations, but they also face several
limitations. For example, two-stage bipartite representation methods
first learn embeddings and then perform clustering over these embeddings
as a separate step~\cite{gao2018bine,jing2024sterling,XSimGCL}, so the learned
representations are not necessarily optimized for cluster formation.
Another line applies deep attributed unipartite graph clustering models
to bipartite graphs~\cite{bhowmick2024dgcluster,shah2024neurocut,DeSE}. Since these models are mainly developed for homogeneous unipartite
graphs, they usually require constructing a single target-side graph
before optimization. Such a static projection may not preserve
alternating-path dependencies or evidence-specific directional
semantics, resulting in suboptimal performance.

To overcome these limitations, we propose \ourname{}, a cut-guided
attributed bipartite graph clustering framework with adaptive
structure--attribute fusion. For target-side clustering, \ourname{}
derives complementary structure-dominant and attribute-dominant
higher-order affinities from bipartite interactions and target-side
attributes rather than representing all evidence with a single fixed
target-side affinity. The structure-dominant evidence emphasizes
interaction-based proximity derived from cross-type links, whereas the
attribute-dominant evidence emphasizes semantic relatedness supported
by target-side features. The two evidence groups are encoded in
separate branches before node-wise fusion, avoiding premature mixing
while preserving evidence-specific and directional information. Since
the usefulness of neighborhood structure and attribute semantics can
vary across target nodes, a node-wise adaptive fusion mechanism
combines the two branches for each node. This enables the model to rely
more on structural patterns for nodes with informative interaction
contexts, while emphasizing attribute semantics for nodes with more
discriminative features. Node reliability is further estimated from
cross-branch assignment agreement and relation confidence and used to
weight the subsequent higher-order cut objective, which promotes
compact intra-cluster association and weak inter-cluster connectivity
over the induced target-side relations. In this way, higher-order
evidence modeling, dual-branch encoding, adaptive structure--attribute
fusion, and clustering-oriented optimization are integrated into a
unified attributed bipartite graph clustering framework. In a nutshell,
the main
contributions of this paper are as follows.

\stitle{Higher-Order Structure--Attribute Fusion Strategy.}
From the original bipartite interactions and target-side attributes,
we derive complementary structure-dominant and attribute-dominant
higher-order affinities rather than representing all evidence with a
single fixed target-side affinity. We further design separate
evidence-specific branches with a node-wise adaptive fusion mechanism,
enabling the model to preserve directional higher-order semantics and
adapt to heterogeneous evidence across target nodes.

\stitle{Reliability-Weighted Branch-Aware Cut Optimization.}
We formulate a reliability-weighted higher-order cut objective that
evaluates the structure-dominant and attribute-dominant affinities
separately. Node contributions are modulated by cross-branch assignment
agreement and relation confidence, while the two branch-specific cut
terms are coordinated by the learned fusion preference. The objective
directly aligns the learned assignments with globally coherent cluster
structures over the induced higher-order relations.

\stitle{Comprehensive Experiments.}
Extensive experiments on five real-world attributed bipartite graphs
show that \ourname{} achieves superior clustering performance against
thirteen representative competitors. The comparisons over ACC, F1, NMI,
and ARI verify its overall effectiveness, while ablation and sensitivity
studies further examine the roles of higher-order evidence modeling,
adaptive structure-attribute fusion, and cut-guided clustering
optimization.
\begin{figure*}[t]
    \centering
    \includegraphics[
        width=0.9\textwidth
    ]{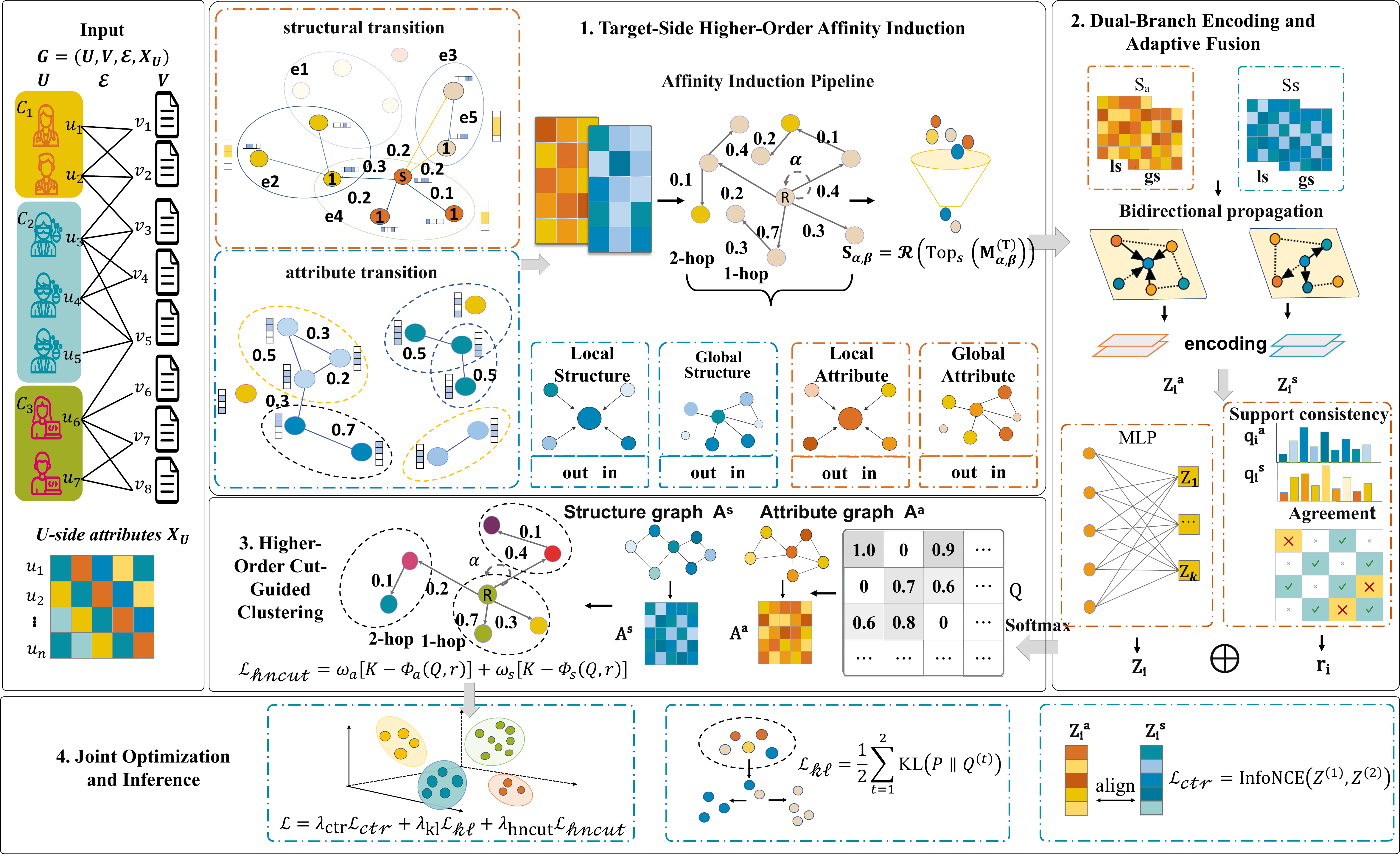}
    \vspace{-0.15cm}
    \caption{Overall framework of \ourname{}. The proposed method consists of
    target-side higher-order affinity induction, dual-branch encoding and
    adaptive fusion, higher-order cut-guided clustering, and joint optimization
    and inference.}
    \label{fig:framework}
    \vspace{-0.25cm}
\end{figure*}

\section{Related Work}
\label{sec:related}

\stitle{Optimization-based bipartite graph clustering methods} 
typically rely on explicit objectives or predefined
affinity measures. Classical approaches include KMeans
\citep{macqueen1967kmeans}, NMF \citep{lee1999nmf}, and 
NCut
\citep{shi2000ncut,ng2002spectral,vonluxburg2007tutorial}, which perform centroid-based,
factorization-based, and spectral clustering, respectively. HOPE
models higher-order target-side proximity with perspective vectors
\citep{yang2024hope}, while TPO constructs attribute-aware multi-scale
affinities over bipartite structures \citep{yang2024tpo}. JetBGC
jointly learns robust embeddings and fuses complementary bipartite
structures \citep{li2025jetbgc}. 
Although interpretable, these methods
largely rely on predefined affinity constructions or optimization
procedures, which can limit their flexibility in integrating
heterogeneous structural and attribute evidence.
Related studies examine attributed bipartite similarity, biclique-preserving
clustering, as well as conductance and higher-order graph clustering
~\citep{ou2026ahpp,Lin2026BicliqueClustering,Lin2023ConductanceClustering,
Lin2024PSMC,Lin2025PeelingHigherOrderClustering}.


\stitle{Learning-based bipartite graph clustering methods}
learn node representations or cluster assignments from graph structure
and node attributes, building on advances in network embedding and deep
graph clustering
\citep{perozzi2014deepwalk,grover2016node2vec,xie2016dec,
kipf2016gae,wang2019daegc}.
Complementary work explores attribute-aware community search, attributed
hypergraph clustering, personalized diffusion, and topology--attribute
augmentation~\citep{Lin2026AttributeConductance,Wang2026LNAHC,
Ni2026AttributedHypergraphClustering,Lin2026DualChannelPPR,Liu2025CoATA}.
For bipartite representation
learning, BiNE models explicit cross-type links together with implicit
same-side relations \citep{gao2018bine}, whereas GEBE preserves
multi-hop structural proximity in bipartite networks \citep{GEBE}.
XSimGCL further improves representation quality through contrastive
learning \citep{XSimGCL}. 
Although these methods produce informative
embeddings, their objectives do not directly optimize target-side
cluster formation.Another line adapts deep clustering methods developed for attributed
unipartite graphs to bipartite data.
SDCN combines auto-encoding with
graph convolution \citep{bo2020sdcn}; DCRN improves discriminability
by reducing dual correlations \citep{liu2022dcrn}; DGAC develops a
diffusion-based graph-agnostic clustering framework \citep{DGAC}; and
DeSE optimizes deep structural entropy \citep{DeSE}.Such adaptations
operate on a derived target-side graph, which may not fully retain
alternating-path dependencies or evidence-specific directionality. In
contrast, \ourname{} induces multiple sparse higher-order affinities,
maintains structure-dominant and attribute-dominant evidence in
separate branches before adaptive fusion, and performs cut-guided
optimization for target-side clustering.

\section{Preliminaries}
Let \(\mathcal{G}=(\mathcal{U}\cup\mathcal{V},\mathcal{E},
\mathbf{X}_{\mathcal U})\) be an attributed bipartite graph, where
\(\mathcal{U}=\{u_1,\ldots,u_n\}\) is the target-side node set and
\(\mathcal{V}=\{v_1,\ldots,v_m\}\) is the auxiliary-side node set. The
edge set
\(\mathcal{E}\subseteq\mathcal{U}\times\mathcal{V}\) contains only
cross-type edges. The original target-side attributes are stacked into
the nonnegative matrix
\(\mathbf X_{\mathcal U}\in\mathbb R_{\geq0}^{n\times d_a}\), while
nodes in \(\mathcal V\) are assumed to have no attributes. Relation
induction uses \(\mathbf X_{\mathcal U}\) directly, whereas the encoder
input is
\(\mathbf X^a=\mathcal T(\mathbf X_{\mathcal U})
\in\mathbb R^{n\times d_x}\), where \(\mathcal T\) is either the
identity mapping or truncated SVD. The bipartite adjacency matrix is
\(\mathbf B\in\mathbb R_{\geq0}^{n\times m}\), where
\(\mathbf B_{ij}=w(u_i,v_j)\) if
\((u_i,v_j)\in\mathcal E\), and \(\mathbf B_{ij}=0\) otherwise.
For unweighted graphs, \(w(u_i,v_j)=1\). The degree matrices are
\(\mathbf D_{\mathcal U}\) and \(\mathbf D_{\mathcal V}\), with
\(\mathbf D_{\mathcal U}[i,i]=\sum_j\mathbf B_{ij}\) and
\(\mathbf D_{\mathcal V}[j,j]=\sum_i\mathbf B_{ij}\). Throughout the
paper, bold uppercase letters denote matrices and bold lowercase
letters denote vectors. For a matrix \(\mathbf M\),
\(\mathbf M[i]\) denotes its \(i\)-th row and
\(\mathbf M_{ij}\) its \((i,j)\)-th entry.

Given \(\mathcal G\) and the cluster number \(K\), attributed
bipartite graph clustering partitions the target node set
\(\mathcal U\) into disjoint clusters
\(\mathcal C=\{\mathcal C_1,\ldots,\mathcal C_K\}\), where
\(\mathcal C_p\cap\mathcal C_q=\varnothing\) for \(p\neq q\) and
\(\bigcup_{k=1}^{K}\mathcal C_k=\mathcal U\).
\footnote{Following prior bipartite graph clustering studies
\citep{yang2024tpo,kim2022abc}, clustering
generally partitions a designated target side, whereas co-clustering
partitions both \(\mathcal U\) and \(\mathcal V\).}
Nodes within a cluster should exhibit similar bipartite interaction
patterns and target-side attribute semantics, whereas nodes in
different clusters should be dissimilar. Because target-side edges are
unobserved, target relations must be inferred from shared auxiliary
neighbors, alternating paths, and target attributes. The model learns
a target-side representation
\(\mathbf Z\in\mathbb R^{n\times d_z}\). During training, a
row-stochastic soft assignment matrix
\(\mathbf Q\in\mathbb R_{\geq0}^{n\times K}\), with
\(\sum_{k=1}^{K}Q_{ik}=1\), is used to formulate differentiable
clustering objectives.

\section{\ourname: The Proposed Solution}
\label{sec:method}

In this section, we present \ourname{} (Figure~\ref{fig:framework}), a
cut-guided attributed bipartite graph clustering framework with
adaptive structure--attribute fusion.Since target--target edges are
not directly observed, the central problem is to infer reliable
target-side relations from bipartite interactions and target
attributes.To this end, \ourname{} induces structure-dominant and
attribute-dominant higher-order affinities, processes the two evidence
groups through separate branches, adaptively fuses them at the node
level, and optimizes the partition with a
reliability-weighted branch-aware higher-order cut objective.

\subsection{Target-Side Higher-Order Affinity Induction}
\label{sec:relation-induction}

Since target-side connections are unobserved, we infer them from
cross-type interactions and target attributes. We first construct
channel-specific target-side transitions and then extend them into
sparse higher-order affinity graphs.

Let
$\mathbf X_{\mathcal U}\in\mathbb R_{\geq0}^{n\times d_a}$
denote the original nonnegative target-side attribute matrix. We use $\mathcal R(\cdot)$ to denote row
normalization. The structural transition follows an alternating
$\mathcal U\!\rightarrow\!\mathcal V\!\rightarrow\!\mathcal U$
path, whereas the attribute transition treats attribute dimensions as
auxiliary semantic objects:
\begin{equation}
\begin{aligned}
\mathbf P_s
&=
\mathcal R\!\left(
(\mathbf D_{\mathcal U}^{s})^{-1}
\mathbf B
(\mathbf D_{\mathcal V}^{s})^{-1}
\mathbf B^\top
\right),\\
\mathbf P_a
&=
\mathcal R\!\left(
(\mathbf D_{\mathcal U}^{a})^{-1}
\mathbf X_{\mathcal U}
(\mathbf D_{\mathcal A}^{a})^{-1}
\mathbf X_{\mathcal U}^{\top}
\right).
\end{aligned}
\label{eq:base-transitions}
\end{equation}
Here, the four diagonal matrices contain the corresponding structural
and attribute degrees. Accordingly, $\mathbf P_s[i,j]$ characterizes
structural proximity supported by bipartite interactions, whereas
$\mathbf P_a[i,j]$ measures target-side relatedness supported by shared
attribute semantics. The degree normalization suppresses the excessive
influence of highly connected auxiliary nodes and frequently occurring
attributes~\citep{zhou2006hypergraphs}. Each base operator describes one induced target-side transition and
therefore captures only limited-range dependencies. We fuse the two
channels before higher-order propagation:
\begin{equation}
\mathbf P_\beta
=
(1-\beta)\mathbf P_s+\beta\mathbf P_a,
\qquad
\beta\in[0,1].
\end{equation}
The coefficient $\beta$ controls the relative contribution of
structural and attribute-induced transitions. Initializing the affinity
state with
$\mathbf M_{\alpha,\beta}^{(0)}=\mathbf I_n$, we perform restart
propagation over $\mathbf P_\beta$ and retain the strongest relation
scores after convergence~\citep{tong2006fast,ou2026ahpp}:
\begin{equation}
\begin{aligned}
\mathbf M_{\alpha,\beta}^{(t+1)}
&=
\alpha\mathbf I_n
+
(1-\alpha)
\mathbf M_{\alpha,\beta}^{(t)}
\mathbf P_\beta,\\
\mathbf S_{\alpha,\beta}
&=
\mathcal R\!\left(
\operatorname{Top}_{s}
\left(
\mathbf M_{\alpha,\beta}^{(T)}
\right)
\right),
\end{aligned}
\label{eq:higher-order-relation}
\end{equation}
where $T$ denotes the converged iteration and $s$ is the number of
retained relations per row. 
$\mathbf S_{\alpha,\beta}$ defines a sparse higher-order affinity
graph; row-wise sparsification limits weak diffusion links while
preserving the strongest target-side relations
\citep{klicpera2019diffusion}.

The restart probability $\alpha$ determines the effective propagation
range, while $\beta$ controls the structural--attribute composition.
Since $\mathbf P_s$ and $\mathbf P_a$ are row-stochastic, the converged
affinity state is nonnegative and row-stochastic, with expected
propagation length $(1-\alpha)/\alpha$. These properties are formalized
in Proposition~D.1 of our full paper. Different
$(\alpha,\beta)$ settings yield complementary affinity graphs covering
local/global propagation ranges and structure-/attribute-dominant
evidence. The common four-profile instantiation used in all experiments is
reported in Section~A.5 of our full paper.

Row-wise Top-$s$ sparsification generally makes
$\mathbf S_{\alpha,\beta}$ asymmetric. An outgoing relation identifies
the neighbors selected by a source node, whereas an incoming relation
reflects the support received from other target nodes. We therefore
retain both directional operators:
\begin{equation}
 \mathbf S_{\alpha,\beta}^{\mathrm{out}}
=
\mathbf S_{\alpha,\beta},
\qquad
\mathbf S_{\alpha,\beta}^{\mathrm{in}}
=
\mathcal R\!\left(
(\mathbf S_{\alpha,\beta}^{\mathrm{out}})^\top
\right).   
\end{equation}
The two operators preserve complementary directional semantics and
serve as the relation inputs to the subsequent dual-branch encoder.
\subsection{Dual-Branch Encoding with Adaptive Fusion}
\label{sec:dual-branch-fusion}

The induced affinity views differ in propagation range and evidence
emphasis, and a single encoder may mix structural and attribute patterns
prematurely. We therefore partition them into structure-dominant and
attribute-dominant groups, $\mathcal I_s$ and $\mathcal I_a$, and
encode the two groups separately. Each group contains local/global
profiles and their outgoing/incoming operators; the grouping is
predefined, while view weights are learned during optimization.

\stitle{Evidence-group aggregation.}
Views within the same evidence group share a dominant evidence type but
describe target-side dependencies at different propagation scales. We
learn their relative contributions by assigning a trainable score to
each view:
\begin{equation}
\begin{aligned}
\pi_m^g
&=
\frac{\exp(\theta_m^g)}
{\sum_{j\in\mathcal I_g}\exp(\theta_j^g)},
\qquad
m\in\mathcal I_g,\\
\bar{\mathbf S}_\delta^g
&=
\sum_{m\in\mathcal I_g}
\pi_m^g\mathbf S_{m,\delta}^g,
\qquad
\delta\in\{\mathrm{out},\mathrm{in}\},
\end{aligned}
\label{eq:evidence-aggregation}
\end{equation}
where $g\in\{s,a\}$ and $\theta_m^g$ is optimized jointly with the
model. The outgoing and incoming operators of the same profile share a
common weight, maintaining a consistent local--global preference across
directions. Aggregation is restricted to the same evidence group, so
structural and attribute relations remain separated before node-wise
fusion.

We estimate relation confidence from its average support and
cross-profile consistency. For evidence group $g$ and direction
$\delta$, we compute
\begin{equation}\small
\begin{aligned}
\mathbf E_\delta^g
&=
\operatorname{Mean}_{m\in\mathcal I_g}(\mathbf S_{m,\delta}^g),
\qquad
\mathbf V_\delta^g
=
\operatorname{Var}_{m\in\mathcal I_g}
(\mathbf S_{m,\delta}^g),\\
c_{ij}^{g,\delta}
&=
\operatorname{clip}\!(
\frac{1}{2}
[
\frac{\mathbf E_\delta^g[i,j]}
{\|\mathbf E_\delta^g\|_{\max}+\epsilon}
+
1-
\frac{\mathbf V_\delta^g[i,j]}
{\|\mathbf V_\delta^g\|_{\max}+\epsilon}],
0,1).
\end{aligned}
\end{equation}
Accordingly, a retained relation receives high confidence when it is
strongly supported across the profiles and exhibits low variation.
During training, we perturb only the nonzero entries of each aggregated
relation operator. Let $\mathbf P^{g,\delta}$ denote the
confidence-dependent retention probabilities and
$\boldsymbol\Xi^{g,\delta}$ the corresponding Bernoulli mask. We form
\begin{equation}
\widetilde{\mathbf S}^{g,\delta}
=(
\boldsymbol\Xi^{g,\delta}
\odot
\bar{\mathbf S}^{g,\delta})
\oslash
\mathbf P^{g,\delta},
\Xi_{ij}^{g,\delta}
\sim
\operatorname{Bernoulli}
\!\left(p_{ij}^{g,\delta}\right).\end{equation}
Higher-confidence relations are retained more frequently, while the
rescaling preserves their expected weights. Two independent
perturbations are used as relation inputs to the shared encoder. The
The confidence-to-retention mapping and its parameters are
given in Section~A.4 of our full paper.

\stitle{Bidirectional branch encoding.} Using the encoder attribute input $\mathbf X^a$ in
Preliminaries, we construct the structural input by
propagating it via the original alternating bipartite path:
\begin{equation}
\mathbf X^s
=
(\mathbf D_{\mathcal U}^{s})^{-1}
\mathbf B
(\mathbf D_{\mathcal V}^{s})^{-1}
\mathbf B^\top
\mathbf X^a.
\end{equation}
This operation can be evaluated sequentially without explicitly forming
$\mathbf B\mathbf B^\top$. Because $\mathbf X^s$ and $\mathbf X^a$ emphasize interaction patterns
and attribute semantics, respectively, the two branches use independent
parameters. For branch $g\in\{s,a\}$ and direction
$\delta\in\{\mathrm{out},\mathrm{in}\}$, we define
\begin{equation}
\begin{aligned}
\mathbf Z_\delta^g
&=
\bar{\mathbf S}_\delta^g
\sigma\!\left(
\bar{\mathbf S}_\delta^g
\mathbf X^g
\mathbf W_{\delta,1}^g
\right)
\mathbf W_{\delta,2}^g,\\
\mathbf Z^g
&=
\operatorname{Norm}\!\left(
\frac{
\mathbf Z_{\mathrm{out}}^g+
\mathbf Z_{\mathrm{in}}^g
}{2}
\right).
\end{aligned}
\label{eq:dual-branch-encoding}
\end{equation}
Here, $\mathbf W_{\delta,1}^g$ and
$\mathbf W_{\delta,2}^g$ are branch- and direction-specific
parameters, $\sigma(\cdot)$ denotes a nonlinear activation, and
$\operatorname{Norm}(\cdot)$ performs row-wise $\ell_2$
normalization. Bias terms are omitted for clarity. During training,
$\bar{\mathbf S}_\delta^g$ denotes the corresponding perturbed
operator in the current forward pass.

The two propagation operations aggregate information over the induced
higher-order neighborhoods rather than treating the affinities as
static similarities. Accordingly, $\mathbf Z^s$ captures
topology-supported interaction patterns, whereas $\mathbf Z^a$
preserves attribute-supported semantic relations. The two branches can
agree on consistent evidence while retaining complementary cues when
structural and attribute information differs.

\stitle{Node-wise adaptive fusion.}
A fixed graph-level coefficient assumes that all target nodes share the
same structural--attribute preference, although the quality of
structural neighborhoods and attribute information varies across
nodes. We therefore learn a node-specific gate from the two branch
representations:
\begin{equation}\small
g_i=
\sigma(
\operatorname{MLP}(
[\mathbf z_i^a;\mathbf z_i^s])),
\mathbf z_i=
\frac{
g_i\mathbf z_i^a+
(1-g_i)\mathbf z_i^s
}{
\left\|
g_i\mathbf z_i^a+
(1-g_i)\mathbf z_i^s
\right\|_2
},
\label{eq:adaptive-fusion}
\end{equation}
The value $g_i\in (0,1)$  controls the contribution of the attribute branch,
whereas $1-g_i$ controls that of the structural branch. When all
$g_i$ are fixed to the same constant,
Eq.~\eqref{eq:adaptive-fusion} reduces to globally weighted fusion,
making fixed fusion a special case of the proposed mechanism.
We further estimate node reliability $r_i$ from cross-branch
assignment agreement and relation confidence to weight the cut
objective.

\stitle{Cross-branch reliability estimation.}
We map the structural and attribute representations to a shared set of
learnable cluster prototypes, producing branch-level soft assignments
$\mathbf Q^s$ and $\mathbf Q^a$. Since both branches share the same
prototypes, their cluster coordinates have consistent meanings. We
measure their assignment agreement for node $u_i$ as
$\rho_i
=
\left\langle
\mathbf q_i^a,
\mathbf q_i^s
\right\rangle,$
where a larger value indicates that the two evidence channels support
similar cluster memberships. We then aggregate the edge confidence defined above into the node-level
relation confidence as follows:
\begin{equation}
c_i^{g,\delta}
=
\frac{1}{n}
\sum_{j=1}^{n}
c_{ij}^{g,\delta},
\qquad
c_i
=
\frac{1}{4}
\sum_{g\in\{s,a\}}
\sum_{\delta\in\{\mathrm{out},\mathrm{in}\}}
c_i^{g,\delta}.
\end{equation}
Finally, we define node reliability as
\begin{equation}
r_i
=
\operatorname{clip}\!\left(
\frac{\rho_i+c_i}{2},
\epsilon_r,
1
\right),
\label{eq:node-reliability}
\end{equation}
where $\epsilon_r>0$ is a small lower bound. A large $r_i$ indicates
that compatible branch-level assignments are supported by stable
higher-order relations. We use $r_i$ to weight the contribution of
node $u_i$ in the subsequent cut-guided objective.

\subsection{ Higher-Order Cut-Guided Clustering}
\label{sec:higher-order-cut}

Although the fused representation integrates structural interactions
and attribute semantics, local similarity in the representation space
does not necessarily induce a globally well-separated partition. We
therefore evaluate the soft assignments directly against the induced
structural and attribute higher-order relations, encouraging strong
intra-cluster association and weak inter-cluster connectivity. By the shared learnable prototypes
$\{\boldsymbol\mu_k\}_{k=1}^{K}$, we compute the fused soft assignment
of target node $u_i$ to cluster $k$ as follows:
\begin{equation}
q_{ik}
=
\frac{
\left(
1+\|\mathbf z_i-\boldsymbol\mu_k\|_2^2
\right)^{-1}
}{
\sum_{j=1}^{K}
\left(
1+\|\mathbf z_i-\boldsymbol\mu_j\|_2^2
\right)^{-1}
}.
\end{equation}
This yields $\mathbf Q=[q_{ik}]\in\mathbb R^{n\times K}$. Because
the fused, structural, and attribute representations share the same
prototypes, their assignments lie in a common cluster coordinate
system. Differences between branch-level assignments can therefore be
interpreted as evidence disagreement rather than arbitrary
permutations of independently learned cluster indices.

For each evidence type $g\in\{a,s\}$, we construct a nonnegative
symmetric affinity for the cut objective:
\begin{equation}
\mathbf A^g
=
\operatorname{Sym}\!\left(
\frac{
\bar{\mathbf S}_{\mathrm{out}}^g+
(\bar{\mathbf S}_{\mathrm{in}}^g)^\top
}{2}
\right),
\mathbf D^g
=
\operatorname{diag}
\left(
\mathbf A^g\mathbf 1
\right),
\end{equation}
where
$\operatorname{Sym}(\mathbf M)=(\mathbf M+\mathbf M^\top)/2$.
Symmetrization is used only in the cut objective, for which a
nonnegative symmetric affinity is required. The outgoing and incoming
semantics remain separately preserved by the bidirectional encoders.

Let $\mathbf R=\operatorname{diag}(\mathbf r)$ and define
$\widetilde{\mathbf Q}=\mathbf R^{1/2}\mathbf Q$. For evidence type
$g$, we formulate the reliability-weighted normalized association as
\begin{equation}
\Phi_g(\mathbf Q,\mathbf r)
=
\operatorname{Tr}\!\left[
\widetilde{\mathbf Q}^\top
\mathbf A^g
\widetilde{\mathbf Q}
\left(
\widetilde{\mathbf Q}^\top
\mathbf D^g
\widetilde{\mathbf Q}
+
\epsilon\mathbf I
\right)^{-1}
\right].
\label{eq:soft-association}
\end{equation}
The numerator measures soft within-cluster association under evidence
type $g$, whereas the denominator contains the corresponding
reliability-weighted cluster volumes. Volume normalization prevents
large clusters or high-degree nodes from dominating the objective
solely through their total connection mass, while
$\epsilon\mathbf I$ ensures numerical stability. A larger $\Phi_g$
therefore indicates stronger within-cluster association after volume
normalization.

We coordinate the structural and attribute cut terms using the fusion
behavior learned above:
\begin{equation}
\bar g
=
\frac{1}{n}\sum_{i=1}^{n}g_i,
\quad
\omega_a
=
\operatorname{sg}(\bar g),
\quad
\omega_s
=
1-\omega_a,
\end{equation}
where $\operatorname{sg}(\cdot)$ denotes stop-gradient. The mean gate
summarizes the overall evidence preference of the fused representation,
while stop-gradient prevents the model from reducing the cut loss
merely by shifting its weight toward the easier branch. We define
\begin{equation}
\mathcal L_{\mathrm{hncut}}
=
\omega_a
\left[
K-\Phi_a(\mathbf Q,\mathbf r)
\right]
+
\omega_s
\left[
K-\Phi_s(\mathbf Q,\mathbf r)
\right].
\label{eq:hncut-loss}
\end{equation}
Minimizing this objective strengthens normalized within-cluster
association in both evidence groups. Unlike a cut objective defined on
a single fixed target-side affinity, the proposed formulation retains
branch-specific clustering signals and coordinates them only at the
objective level.

\stitle{Theorem 1 (Connection to branch-aware normalized cut).}
Let $\mathbf H\in\{0,1\}^{n\times K}$ be a hard cluster-indicator
matrix whose clusters have nonzero volume. Suppose that $r_i=1$ for all
target nodes and let $\epsilon\rightarrow0$. For each
$g\in\{a,s\}$, we have
$K-\Phi_g(\mathbf H,\mathbf 1)
=
\operatorname{NCut}_{\mathbf A^g}(\mathcal C).$
Thus,
$
\mathcal L_{\mathrm{hncut}}
=
\omega_a
\operatorname{NCut}_{\mathbf A^a}(\mathcal C)
+
\omega_s
\operatorname{NCut}_{\mathbf A^s}(\mathcal C),$
which shows that Eq.~\eqref{eq:hncut-loss} is a
reliability-weighted soft relaxation of branch-aware normalized cut.

\textit{The proof is provided in Section~D.2 of our full paper.}

\subsection{Joint Optimization and Inference}
\label{sec:optimization}

The higher-order cut objective shapes the global partition structure;
however, the representations and assignments can be unstable during
early training. We therefore combine it with contrastive consistency
across perturbed relation views and KL-based self-training for
assignment refinement.

During training, two independently perturbed relation views are
processed by the shared encoder, producing row-normalized
representations $\mathbf Z^{(1)}$ and $\mathbf Z^{(2)}$ together with
soft assignments $\mathbf Q^{(1)}$ and $\mathbf Q^{(2)}$. Let
$
\mathbf S^{12}
=
\mathbf Z^{(1)}
{\mathbf Z^{(2)}}^\top/\tau
$
be the cross-view similarity matrix and 
$\mathbf y=[1,\ldots,n]$ be the node-identity labels. We use the
symmetric contrastive objective
\begin{equation}
\mathcal L_{\mathrm{ctr}}
=
\frac{1}{2}
\left[
\operatorname{CE}(\mathbf S^{12},\mathbf y)
+
\operatorname{CE}((\mathbf S^{12})^\top,\mathbf y)
\right],
\end{equation}
where $\tau$ is the temperature parameter. The objective aligns the
same node across the two perturbations while treating the remaining
nodes as negatives, improving robustness to local variations in the
induced relations.

We further average the two predictions as
$\mathbf Q=(\mathbf Q^{(1)}+\mathbf Q^{(2)})/2$ and construct the
sharpened target distribution
\begin{equation}\small
p_{ik}=
\frac{
q_{ik}^2/\sum_{i'}q_{i'k}
}{
\sum_{j=1}^{K}
q_{ij}^2/\sum_{i'}q_{i'j}
},
\mathcal L_{\mathrm{kl}}=
\frac{1}{2}
\sum_{t=1}^{2}
\operatorname{KL}(
\mathbf P\,\|\,\mathbf Q^{(t)}).
\end{equation}
Squaring the assignments emphasizes confident predictions, while
cluster-frequency normalization limits the dominance of frequently
selected clusters. The target distribution is detached when evaluating
the KL loss to provide stable supervision for both perturbations. The higher-order cut loss is evaluated over the two perturbed forward
passes and averaged. The complete training objective is
\begin{equation}
\mathcal L
=
\lambda_{\mathrm{ctr}}\mathcal L_{\mathrm{ctr}}
+
\lambda_{\mathrm{kl}}\mathcal L_{\mathrm{kl}}
+
\lambda_{\mathrm{hncut}}\mathcal L_{\mathrm{hncut}}.
\label{eq:overall-loss}
\end{equation}
The higher-order cut term is activated after an initial warm-up period
and gradually increased to its prescribed weight, allowing the encoder
and cluster prototypes to reach a stable state before stronger global
clustering guidance is introduced. All encoder parameters, within-group view weights, fusion-gate
parameters, and cluster prototypes are jointly optimized by
Eq.~\eqref{eq:overall-loss}. During inference, stochastic relation
perturbations are disabled, and the final target-side partition is
obtained by $K$-Means on the fused representation
$\mathbf Z$.

\begin{table}[t]
\centering
\setlength{\tabcolsep}{5.0pt}
\renewcommand{\arraystretch}{1.05}
\resizebox{1.0\columnwidth}{!}{
\begin{tabular}{lrrrr}
\toprule
& $|\mathcal{U}|$
& $|\mathcal{V}|$
& $|\mathcal{E}|$
& $K$ \\
\midrule
CiteSeer \citep{sen2008collective}
& 1{,}237 & 742 & 1{,}665 & 6 \\
Cora \citep{sen2008collective}
& 1{,}312 & 789 & 2{,}314 & 7 \\
MovieLens \citep{harper2015movielens}
& 6{,}040 & 3{,}883 & 1{,}000{,}209 & 21 \\
Flickr \citep{tang2009relational}
& 3{,}785 & 3{,}295 & 46{,}541 & 9 \\
BlogCatalog \citep{tang2009relational}
& 5{,}196 & 5{,}196 & 343{,}486 & 6 \\
\bottomrule
\end{tabular}
}
\caption{Statistics of the evaluated datasets. }
\label{tab:dataset-statistics}
\end{table}

\definecolor{rankone}{RGB}{185,185,255}
\definecolor{ranktwo}{RGB}{215,215,255}
\definecolor{rankthree}{RGB}{235,235,255}
\providecommand{\rI}[1]{\cellcolor{rankone}\textbf{#1}}
\providecommand{\rII}[1]{\cellcolor{ranktwo}#1}
\providecommand{\rIII}[1]{\cellcolor{rankthree}#1}

\begin{table*}[t]
\centering
\setlength{\tabcolsep}{1.4pt}
\renewcommand{\arraystretch}{1.02}
\resizebox{\textwidth}{!}{
\begin{tabular}{l|cccc|cccc|cccc|cccc|cccc}
\hline
\multirow{2}{*}{\textbf{Algorithm}}
& \multicolumn{4}{c|}{\textbf{CiteSeer}}
& \multicolumn{4}{c|}{\textbf{Cora}}
& \multicolumn{4}{c|}{\textbf{MovieLens}}
& \multicolumn{4}{c|}{\textbf{Flickr}}
& \multicolumn{4}{c}{\textbf{BlogCatalog}} \\
\cline{2-21}
& ACC \textuparrow & F1 \textuparrow & NMI \textuparrow & ARI \textuparrow
& ACC \textuparrow & F1 \textuparrow & NMI \textuparrow & ARI \textuparrow
& ACC \textuparrow & F1 \textuparrow & NMI \textuparrow & ARI \textuparrow
& ACC \textuparrow & F1 \textuparrow & NMI \textuparrow & ARI \textuparrow
& ACC \textuparrow & F1 \textuparrow & NMI \textuparrow & ARI \textuparrow\\
\hline\hline

KMeans
& 0.4197 & 0.3808 & 0.1937 & 0.1640
& 0.3538 & 0.3162 & 0.1462 & 0.0943
& 0.2960 & 0.2389 & 0.3635 & 0.1858
& \rII{0.6434} & \rII{0.6471} & \rII{0.5374} & \rII{0.4205}
& 0.3602 & 0.3646 & 0.2229 & 0.1563 \\

NMF
& 0.2673 & 0.2212 & 0.0501 & 0.0096
& 0.3636 & 0.3402 & 0.2419 & 0.0834
& 0.0955 & 0.0814 & 0.0352 & 0.0052
& 0.2657 & 0.2573 & 0.1465 & 0.0830
& 0.3838 & 0.3441 & 0.2307 & 0.1522 \\

NCut
& 0.2386 & 0.1340 & 0.0144 & 0.0069
& 0.3017 & 0.0918 & 0.0249 & -0.0029
& 0.1165 & 0.0848 & 0.0431 & 0.0119
& 0.2668 & 0.2188 & 0.1610 & 0.0766
& 0.3386 & 0.2863 & 0.1599 & 0.0578 \\

HOPE
& 0.2520 & 0.0210 & 0.2430 & 0.0400
& 0.4190 & 0.1530 & \rIII{0.4200} & \rIII{0.2350}
& 0.1240 & 0.0080 & 0.0620 & 0.0260
& 0.3100 & 0.1110 & 0.2790 & 0.1610
& 0.3710 & 0.1340 & \rIII{0.3590} & \rIII{0.2120} \\

TPO
& \rII{0.6217} & \rIII{0.5260} & \rII{0.3199} & \rII{0.3467}
& \rII{0.6710} & \rII{0.5020} & \rII{0.4740} & \rII{0.4160}
& \rII{0.8960} & \rII{0.6577} & \rI{0.9340} & \rI{0.9050}
& \rIII{0.5273} & \rIII{0.4493} & \rIII{0.4769} & \rIII{0.3612}
& \rII{0.6940} & \rII{0.6620} & \rII{0.5370} & \rII{0.4990} \\

JetBGC
& 0.2130 & 0.2000 & 0.0150 & 0.0040
& 0.3720 & 0.3420 & 0.1510 & 0.1110
& 0.1051 & 0.0769 & 0.0538  & 0.0272
& 0.1770 & 0.1770 & 0.0310 & 0.0150
& 0.2550 & 0.2490 & 0.0310 & 0.0220 \\
\hline

BiNE
& 0.2055 & 0.1974 & 0.0083 & 0.0015
& 0.2014 & 0.1909 & 0.0193 & 0.0063
& 0.0748 & 0.0644 & 0.0151 & 0.0006
& 0.1619 & 0.1598 & 0.0309 & 0.0157
& 0.2119 & 0.1977 & 0.0161 & 0.0098 \\

GEBE
& 0.2534 & 0.1376 & 0.0567 & -0.0030
& 0.3111 & 0.1919 & 0.1571 & -0.0076
& 0.1070 & 0.0726 & 0.0271 & 0.0008
& 0.2840 & 0.2776 & 0.2041 & 0.0938
& 0.2783 & 0.2465 & 0.1399 & 0.0271 \\

XSimGCL
& 0.2264 & 0.2083 & 0.0112 & 0.0650
& 0.2476 & 0.2139 & 0.0408 & 0.0325
& 0.1003 & 0.0861 & 0.0342 & 0.0071
& 0.2704 & 0.2688 & 0.1221 & 0.0726
& 0.3264 & 0.3090 & 0.1195 & 0.0705 \\

SDCN
& \rIII{0.5893} & \rII{0.5321} & \rIII{0.3043} & \rIII{0.3328}
& 0.3087 & 0.0790 & 0.0128 & -0.0008
& 0.3661 & 0.2786 & 0.4636 & 0.2705
& 0.1815 & 0.0854 & 0.0613 & 0.0352
& 0.2625 & 0.1656 & 0.0385 & 0.0320 \\

DCRN
& 0.4907 & 0.4231 & 0.1951 & 0.1904
& \rIII{0.4848} & 0.4039 & 0.2578 & 0.2061
& \rIII{0.4583} & \rIII{0.3608} & \rIII{0.5801} & \rIII{0.3930}
& 0.2539 & 0.2009 & 0.1417 & 0.0779
& 0.2244 & 0.1271 & 0.0413 & 0.0123 \\

DGAC
& 0.2449 & 0.1911 & 0.0137 & 0.0074
& 0.4832 & \rIII{0.4185} & 0.2555 & 0.1785
& 0.2581 & 0.1584 & 0.1704 & 0.1170
& 0.1350 & 0.1053 & 0.2765 & 0.1799
& \rIII{0.4334} & \rIII{0.4317} & 0.1820 & 0.1514 \\

DeSE
& 0.4665 & 0.2994 & 0.2848 & 0.2106
& 0.2959 & 0.2684 & 0.0594 & 0.0509
& 0.1629 & 0.0244 & 0.0248 & 0.0132
& 0.2555 & 0.1812 & 0.1310 & 0.0757
& 0.4196 & 0.3348 & 0.2597 & 0.2015 \\

\hline
\textit{Ours}
& \rI{0.6474} & \rI{0.6043} & \rI{0.3759} & \rI{0.4016}
& \rI{0.6944} & \rI{0.6718} & \rI{0.5061} & \rI{0.4482}
& \rI{0.9105} & \rI{0.8776} & \rII{0.9306} & \rII{0.8734}
& \rI{0.7280} & \rI{0.7316} & \rI{0.5588} & \rI{0.5048}
& \rI{0.8712} & \rI{0.8720} & \rI{0.7113} & \rI{0.7190} \\

\hline
\end{tabular}
}
\caption{Performance comparison with baselines. Top-3 shaded in descending blue intensity.}
\label{tab:main_results_small}
\end{table*}

\section{Experimental Evaluation}\label{sec:experiments}

\subsection{Experimental Setup}
\label{sec:experimental-setup}
 
\stitle{Datasets and Baselines.}
We evaluate \ourname{} on five public attributed bipartite graph
benchmarks: CiteSeer, Cora, MovieLens, Flickr, and BlogCatalog.
Table~\ref{tab:dataset-statistics} summarizes their statistics, while
detailed dataset descriptions are provided in Section~A.1 of our full paper. We compare \ourname{} with thirteen representative methods
described in Related Work. (1) Optimization-based methods include
KMeans \citep{macqueen1967kmeans}, NMF \citep{lee1999nmf}, NCut
\citep{shi2000ncut}, HOPE \citep{yang2024hope}, TPO
\citep{yang2024tpo}, and JetBGC \citep{li2025jetbgc}. (2)
Learning-based methods include BiNE \citep{gao2018bine}, GEBE
\citep{GEBE}, XSimGCL \citep{XSimGCL}, SDCN
\citep{bo2020sdcn}, DCRN \citep{liu2022dcrn}, DGAC
\citep{DGAC}, and DeSE \citep{DeSE}. For baselines requiring
homogeneous-graph inputs, the projection and tuning protocols are
detailed in Section~A.2 of our full paper.

\begin{figure*}[t]
    \centering
    \includegraphics[width=0.92\linewidth]
    {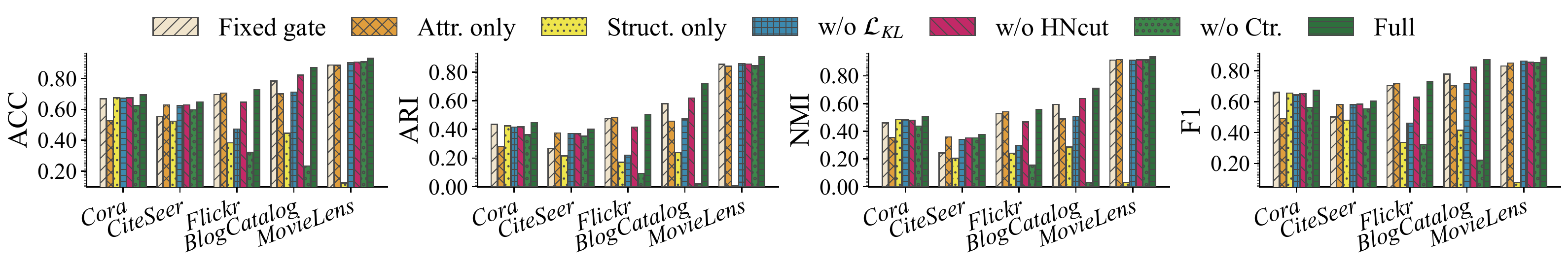}
    \caption{Ablation study of different components evaluated by
    ACC, ARI, NMI, and F1.}
    \label{fig:ablation}
\end{figure*}

\begin{figure*}[t!]
    \centering
    \includegraphics[
        width=0.97\linewidth,
    ]{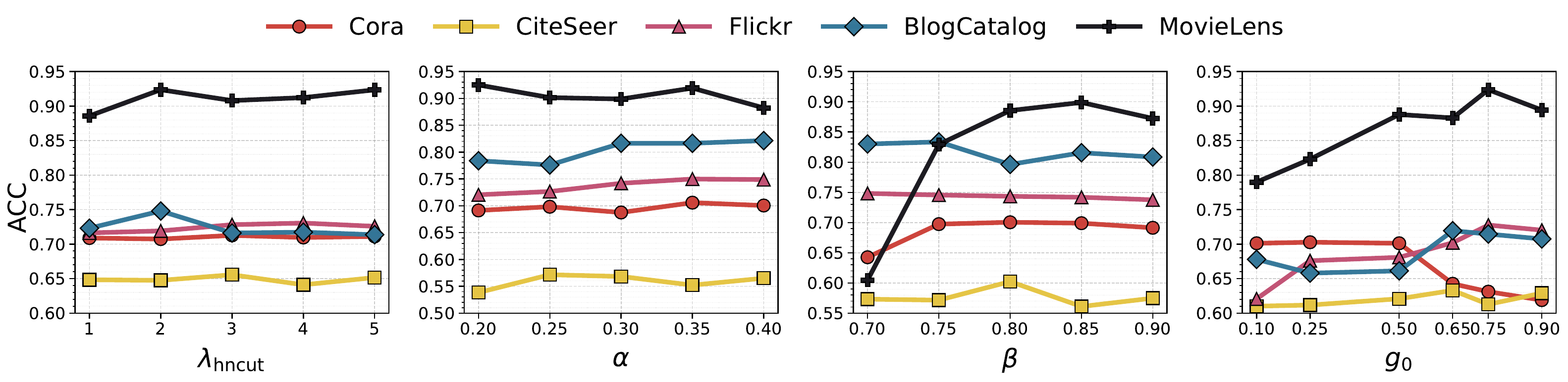}
    \caption{
        Parameter sensitivity of \ourname{} with respect to
        $\lambda_{\mathrm{hncut}}$, $\alpha$,$\beta$, and
        fusion initialization $g_0$.
    }
    \label{fig:hyperparameters}
\end{figure*}

\stitle{Metrics.}
We evaluate the clustering quality by accuracy (ACC), macro-F1 (F1), normalized mutual
information (NMI), and adjusted Rand index (ARI). Higher values indicate better
clustering quality. The cluster number is fixed to the number of ground-truth classes.
During training, ground-truth labels are not used for
representation learning or gradient-based optimization.
For each run, we report all four metrics at the epoch
with the highest external ACC, averaged over five
independent runs.

\stitle{Parameters.} 
Baselines use the configurations recommended by their papers or
implementations; otherwise, parameters follow the reported search
ranges.
\ourname{} is implemented in PyTorch and optimized with Adam using a
learning rate of $10^{-3}$ and weight decay of $10^{-5}$. The hidden
and output dimensions are fixed to 256 and 128, respectively, and each
higher-order relation retains the largest $s=128$ entries per row.
Dataset-specific training budgets, relation parameters, loss
coefficients, and fusion initialization are reported in Section~A.5 of our full paper and remain fixed for five runs.

\subsection{Performance Comparison with Baselines}
\label{sec:overall-performance}

Table~\ref{tab:main_results_small} compares \ourname{} with thirteen
baselines on five attributed bipartite graph datasets. The best,
second-best, and third-best results are highlighted using decreasing
blue intensity. Three observations can be made. (1) \ourname{} achieves the highest mean performance
in 18 of the 20 dataset--metric comparisons, with
consistent improvements across citation, recommendation,
and social-network benchmarks.graphs. (2) Compared with TPO, the strongest bipartite-specific competitor,
\ourname{} achieves gains of 3.48\%, 33.83\%, 6.78\%, and 7.74\% in
ACC, F1, NMI, and ARI on Cora, respectively. The corresponding gains
on Flickr reach 38.06\%, 62.84\%, 17.17\%, and 39.77\%, while ACC and
F1 on BlogCatalog improve by 25.53\% and 31.73\%. These results
show the benefit of jointly exploiting higher-order structural
and attribute evidence. 
(3) 
\ourname{} also outperforms SDCN, DCRN, DGAC, and DeSE under a
common projection and tuning protocol, supporting direct bipartite
modeling while acknowledging possible effects of projection and
preprocessing.
\subsection{Ablation Studies}
\label{sec:ablation-studies}

\stitle{Objective components.}
Figure~\ref{fig:ablation} evaluates variants without
$\mathcal L_{\mathrm{hncut}}$, $\mathcal L_{\mathrm{ctr}}$, or
$\mathcal L_{\mathrm{kl}}$. Removing HNcut reduces NMI and ARI by
16.36\% and 17.61\% on Flickr, showing that the induced higher-order
relations benefit from explicit cut-guided supervision. Excluding the
contrastive term causes ACC reductions of 55.62\% on Flickr and
73.21\% on BlogCatalog, confirming the importance of consistency
across perturbed relation views. Without KL self-training, ARI
decreases by 56.38\% and 34.21\% on Flickr and BlogCatalog,
respectively. Taken together, HNcut provides cluster-structure
guidance, contrastive learning improves stability across relation views, and
KL self-training sharpens cluster assignments. Moreover, replacing the learned node reliability with uniform weights
$r_i=1$ underperforms the full model in all 20 dataset--metric
comparisons; complete five-seed results are reported in Section~C.3 of our full paper.

\stitle{Dual-branch adaptive fusion.}
Figure~\ref{fig:ablation} further compares the full model with
\textit{Fixed gate}, \textit{Attribute only}, and
\textit{Structure only}. The full model achieves the strongest overall
performance, supporting the complementarity of structural and attribute
evidence. The relative contribution of the two branches varies across
datasets: on Cora, the structure-only and attribute-only variants reduce
ACC by 2.88\% and 24.05\%, whereas the structure-only variant produces
an 86.38\% reduction on MovieLens. 
Replacing the node-wise gate with a
shared coefficient also lowers ACC and F1 by 14.72\% and 17.08\% on
CiteSeer. These results support both evidence-specific encoding and
node-wise adaptive fusion. Complete four-metric results are reported in
Section~C.1 of our full paper.
\subsection{Parameter Sensitivity}
\label{subsec:parameter-sensitivity}
Figure~\ref{fig:hyperparameters} examines ACC sensitivity
to $\lambda_{\mathrm{hncut}}$, $\beta$, $\alpha$, and fusion
initialization, which control cut guidance, relation mixing,
propagation range, and initial evidence weighting,
respectively. (1) Positive $\lambda_{\mathrm{hncut}}$
generally improves performance on Flickr, BlogCatalog,
CiteSeer, and MovieLens, whereas Cora remains stable;
the gains saturate at larger values.
(2) Preferred $\alpha$ and $\beta$ values vary across datasets,
but performance remains stable over moderate intervals.
(3) Cora favors structure-oriented initialization, whereas
Flickr, BlogCatalog, and MovieLens favor stronger initial
attribute contributions. Competitive performance at
intermediate values indicates that the learned node-wise
gate refines the initial evidence allocation.

\section{Conclusion}
In this paper, we introduced \ourname{}, a cut-guided framework for
attributed bipartite graph clustering. It extracts complementary
topology-aware and attribute-aware evidence, encodes them with two
dedicated branches, and integrates them through node-wise adaptive
fusion. By adapting structural and attribute contributions per node,
\ourname{} preserves bipartite-specific higher-order semantics and
improves structure--attribute fusion. Moreover, the cut-guided objective encourages compact intra-cluster
association and inter-cluster separation, aligning representation
learning with clustering.
Experiments on five real-world datasets show that  
\ourname{} outperforms thirteen baselines.


\clearpage
\section*{Acknowledgments}
The work is supported in part by the Natural Science Foundation of China (No. 62402399 and 72374173), the Fundamental Research Funds for the Central Universities (No. SWU-XDJH202303). Corresponding authors are Longlong Lin and Tao Jia.

\appendix

\flushbottom
\setcounter{topnumber}{4}
\setcounter{bottomnumber}{2}
\setcounter{totalnumber}{6}
\setcounter{dbltopnumber}{3}
\setlength{\textfloatsep}{6.5pt plus 1.5pt minus 1.5pt}
\setlength{\floatsep}{4.5pt plus 1pt minus 1pt}
\setlength{\intextsep}{6.5pt plus 1.5pt minus 1.5pt}
\setlength{\dbltextfloatsep}{6.5pt plus 1.5pt minus 1.5pt}
\setlength{\dblfloatsep}{4.5pt plus 1pt minus 1pt}
\setlength{\abovecaptionskip}{3pt}
\setlength{\belowcaptionskip}{2.5pt}
\setlength{\abovedisplayskip}{5pt plus 1pt minus 2pt}
\setlength{\belowdisplayskip}{5pt plus 1pt minus 2pt}
\setlength{\abovedisplayshortskip}{2.5pt plus 1pt minus 1pt}
\setlength{\belowdisplayshortskip}{3.5pt plus 1pt minus 1pt}
\setlength{\jot}{2pt}
\setlength{\bibsep}{0pt plus 0.3ex}
\renewcommand{\topfraction}{0.95}
\renewcommand{\bottomfraction}{0.95}
\renewcommand{\textfraction}{0.02}
\renewcommand{\floatpagefraction}{0.88}
\renewcommand{\dbltopfraction}{0.97}
\renewcommand{\dblfloatpagefraction}{0.88}

\setcounter{secnumdepth}{2}
\numberwithin{equation}{section}

\section*{Appendix Content}

\begin{itemize}
    \setlength{\itemsep}{0pt}
    \setlength{\parsep}{0pt}
    \setlength{\parskip}{0pt}
    \setlength{\topsep}{3pt}
    \setlength{\partopsep}{0pt}

    \item \textbf{Appendix~\ref{app:settings}.}
    Reproducibility details, including datasets, baselines,
    evaluation metrics, relation perturbation, and
    dataset-specific configurations.
    \item \textbf{Appendix~\ref{app:training-procedure}.} The complete training and inference procedure, followed by time and storage complexity.
    \item \textbf{Appendix~\ref{app:additional-experiments}.} Additional experiments covering ablations, sensitivity, stability, relation views, directional modeling, cut formulations, efficiency, and scalability.
    \item \textbf{Appendix~\ref{app:proofs}.} Missing proofs for higher-order relation induction and branch-aware normalized cut.
   
\end{itemize}
\vspace{-0.35em}

\section{Reproducibility Details}
\label{app:settings}
This section provides the dataset construction, preprocessing, baseline
protocol, evaluation measures, and implementation settings needed to reproduce
the reported results. 
Ground-truth labels are not used in gradient-based optimization;
the reported results correspond to the epoch with the highest
external ACC. Following the benchmark
protocol of prior work, class information is used to construct the Cora and
CiteSeer bipartite instances and to determine the number of clusters $K$.
Apart from these benchmark-definition steps, node-level labels are accessed
only for computing external clustering metrics.

\subsection{Datasets and Preprocessing}
\label{app:datasets}
Cora and CiteSeer are derived from citation networks by partitioning papers
within each class into the two bipartite sides, removing within-side citation
edges, and discarding isolated nodes. Thus, both sides represent papers, edges
represent citations, and target-side labels denote research topics
\citep{sen2008collective,yang2024tpo}. MovieLens is a user--movie interaction
network, with target-side users grouped by occupation
\citep{harper2015movielens}. Flickr and BlogCatalog are social-network-derived
attributed bipartite instances in which target users are connected to
auxiliary social entities under the adopted preprocessing protocol
\citep{tang2009relational,yang2021effective}. 
Table~\ref{tab:app-dataset-stats} summarizes the
statistics of the processed bipartite graphs.
Let $\mathbf X_{\mathcal U}\in\mathbb R_{\geq0}^{n\times d_a}$ be the
original nonnegative target-side attribute matrix used for relation induction.
The encoder receives $\mathbf X^a=\mathcal T(\mathbf X_{\mathcal U})\in
\mathbb R^{n\times d_x}$, where $\mathcal T$ is either the identity map or
truncated SVD.
CiteSeer and Flickr retain 32 and 256 SVD components,
respectively, whereas Cora, MovieLens, and BlogCatalog
use their original attribute dimensions.
Graph construction, the cluster number, and preprocessing are
fixed across repeated runs.

\begin{table}[t]
\centering
\caption{Statistics of the evaluated attributed bipartite graphs.}
\label{tab:app-dataset-stats}
\small
\setlength{\tabcolsep}{5.0pt}
\renewcommand{\arraystretch}{1.04}
\begin{tabular}{lrrrr}
\toprule
Dataset & $|\mathcal U|$ & $|\mathcal V|$ & $|\mathcal E|$ & $K$ \\
\midrule
CiteSeer    & 1,237 & 742   & 1,665     & 6  \\
Cora        & 1,312 & 789   & 2,314     & 7  \\
MovieLens   & 6,040 & 3,883 & 1,000,209 & 21 \\
Flickr      & 3,785 & 3,295 & 46,541    & 9  \\
BlogCatalog & 5,196 & 5,196 & 343,486   & 6  \\
\bottomrule
\end{tabular}
\end{table}


\subsection{Baseline Details}
\label{app:baseline-details}
The thirteen competitors are organized into two methodological families. Optimization-based methods
include KMeans, NMF, NCut, HOPE, TPO, and JetBGC
\citep{macqueen1967kmeans,lee1999nmf,shi2000ncut,yang2024hope,yang2024tpo,li2025jetbgc}.
Learning-based methods include BiNE, GEBE, XSimGCL, SDCN, DCRN, DGAC, and DeSE
\citep{gao2018bine,GEBE,XSimGCL,bo2020sdcn,liu2022dcrn,DGAC,DeSE}.
For methods that output continuous target-side representations rather than
discrete assignments, KMeans is applied with the ground-truth number of
clusters. We use official or released implementations and their recommended
configurations whenever available. Otherwise, parameters are configured within
the ranges reported by the corresponding study and fixed across all five seeds,
with no seed-specific retuning.

Since
SDCN, DCRN, DGAC, and DeSE require a homogeneous target-side graph, to provide
a common adaptation, we derive the same one-mode graph for all four methods
from $\mathbf B\in\{0,1\}^{|\mathcal U|\times|\mathcal V|}$. Specifically, we compute
$\mathbf C=\operatorname{off}(\mathbf B\mathbf B^\top)$, retain
$\mathbf T=\operatorname{TopK}_{50}(\mathbf C)$, and set
$\mathbf A=\mathbb I[\max(\mathbf T,\mathbf T^\top)>0]$, where
$\operatorname{off}(\cdot)$ removes the diagonal and
$\operatorname{TopK}_{50}$ keeps up to the 50 largest positive entries in
each row.
Thus, two target nodes are adjacent if either selects the other among its 50
strongest shared-neighbor relations. The same projected graph is used by all
four baselines on a given dataset.
No self-loop is introduced during graph conversion. We retain the self-loop
and adjacency-normalization procedures of the released implementations: SDCN
and DCRN add the identity matrix before row normalization, DGAC applies
symmetric normalization, and DeSE receives $\mathbf A$ as a bidirectional
edge-index representation and adds self-loops through its DGL data loader. All
methods use the same raw target-side attribute matrix
$\mathbf X_{\mathcal U}$. No external dimensionality reduction is applied;
method-specific preprocessing in the released implementations is retained.

\subsection{Evaluation Metrics}
\label{app:metrics}
Let $y_i$ and $c_i$ denote the ground-truth and predicted labels of target node
$u_i$, respectively. Since cluster indices are permutation invariant, ACC is
computed after the optimal one-to-one label mapping $\pi$ in Eq.~\eqref{eq:app-acc}:
\begin{equation}
\label{eq:app-acc}
\operatorname{ACC}
=
\max_{\pi}\frac{1}{n}\sum_{i=1}^{n}
\mathbb{I}\!\left[y_i=\pi(c_i)\right].
\end{equation}
Macro-F1 averages the class-wise F1 scores after the same mapping, as defined in Eq.~\eqref{eq:app-macro-f1}:
\begin{equation}
\label{eq:app-macro-f1}
\operatorname{F1}
=
\frac{1}{K}\sum_{k=1}^{K}
\frac{2\operatorname{Prec}_{k}\operatorname{Rec}_{k}}
{\operatorname{Prec}_{k}+\operatorname{Rec}_{k}}.
\end{equation}
NMI measures normalized mutual dependence between the predicted partition $C$
and reference partition $Y$ by Eq.~\eqref{eq:app-nmi}:
\begin{equation}
\label{eq:app-nmi}
\operatorname{NMI}(Y,C)
=
\frac{2I(Y;C)}{H(Y)+H(C)}.
\end{equation}
For contingency-table entries $n_{ij}$, row sums $a_i$, column sums $b_j$, and
$N=\binom{n}{2}$, ARI is calculated using Eq.~\eqref{eq:app-ari}:
\begin{equation}
\label{eq:app-ari}
\operatorname{ARI}
=
\frac{
\sum_{ij}\binom{n_{ij}}{2}
-
\frac{\sum_i\binom{a_i}{2}\sum_j\binom{b_j}{2}}{N}
}{
\frac{1}{2}\!\left[
\sum_i\binom{a_i}{2}+\sum_j\binom{b_j}{2}
\right]
-
\frac{\sum_i\binom{a_i}{2}\sum_j\binom{b_j}{2}}{N}
}.
\end{equation}
ACC and macro-F1 emphasize label-level agreement after alignment, NMI measures
shared partition information, and ARI corrects pairwise agreement for chance.
The four metrics provide complementary views of clustering quality.

\subsection{Confidence-Guided Perturbation}
\label{app:perturbation}
The two stochastic relation views are formed by masking nonzero entries of each
aggregated sparse relation and rescaling retained weights by their sampling
probabilities. For evidence group $g$ and direction $\delta$, let
$\ell^{g,\delta}$ and $h^{g,\delta}$ be the 0.2 and 0.8 quantiles of the
virtual full confidence matrix. Off-support entries take the neutral value
$0.5$ when these quantiles and the global mean $\bar c^{g,\delta}$ are
computed. The confidence map is defined as follows:
{\small
\begin{equation}
\psi(c)=
\begin{cases}
\eta_{\mathrm l}, & c\leq \ell^{g,\delta},\\[2pt]
\eta_{\mathrm l}+(\eta_{\mathrm h}-\eta_{\mathrm l})
\frac{c-\ell^{g,\delta}}{h^{g,\delta}-\ell^{g,\delta}+\epsilon},
& \ell^{g,\delta}<c<h^{g,\delta},\\[7pt]
\eta_{\mathrm h}, & c\geq h^{g,\delta},
\end{cases}
\label{eq:app-confidence-map}
\end{equation}
}
The retention probability for stochastic view $v\in\{1,2\}$ is
\begin{equation}
\begin{aligned}
p_{ij,v}^{g,\delta}=\operatorname{clip}\!\big(&
\kappa_v\psi(c_{ij}^{g,\delta})\\
&+\gamma(c_{ij}^{g,\delta}-\bar c^{g,\delta}),p_{\min},1\big).
\end{aligned}
\label{eq:app-retention-probability}
\end{equation}
We use $\kappa_1=0.95$, $\kappa_2=0.90$, $\eta_{\mathrm l}=0.65$,
$\eta_{\mathrm h}=1.20$, $\gamma=0.35$, and $p_{\min}=0.45$. Sampling
$\xi_{ij,v}^{g,\delta}\sim\operatorname{Bernoulli}(p_{ij,v}^{g,\delta})$
and dividing retained weights by their probabilities preserves the expected
operator, so uncertain relations are perturbed more strongly while repeatedly
supported relations are retained more often. If both virtual quantiles equal
$0.5$, the piecewise component reduces to a two-level rule around the neutral
baseline, while the centered correction continues to distinguish retained
relations.
Related diffusion-based augmentation has also been
investigated~\citep{Lin2026ComplementaryDiffusion}.
Node reliability combines fixed relation confidence $c_i$ with the
differentiable cross-branch agreement
$\rho_i=\langle\mathbf q_i^a,\mathbf q_i^s\rangle$. Off-support entries again
take value $0.5$ when node-level relation confidence is evaluated, and the row
mean is computed from sparse support without materializing an $n\times n$
matrix. Relation confidence therefore carries no gradient, whereas agreement
allows the cut loss to update branch assignments and encoders. Branch-level
cut weights are obtained from the mean fusion gate with stop-gradient.
\subsection{Dataset Configurations}
The model uses Adam with learning rate $10^{-3}$ and weight decay $10^{-5}$,
hidden and output dimensions of 256 and 128, and relation sparsity $s=128$.
Unless explicitly varied in the sensitivity study, every comparison,
ablation, stability run, and efficiency experiment uses the common four-profile
configuration as follows:
{\small
\begin{equation}
\begin{aligned}
\mathrm{LS}&:(\alpha,\beta)=(0.30,0.15), &
\mathrm{GS}&:(\alpha,\beta)=(0.10,0.15),\\
\mathrm{LA}&:(\alpha,\beta)=(0.30,0.85), &
\mathrm{GA}&:(\alpha,\beta)=(0.10,0.85).
\end{aligned}
\label{eq:app-profile-config}
\end{equation}
}
Here, $\alpha=0.30$ and $0.10$ instantiate shorter- and longer-range
propagation, while $\beta=0.15$ and $0.85$ produce structure- and
attribute-dominant transitions through
$\mathbf P_\beta=(1-\beta)\mathbf P_s+\beta\mathbf P_a$. Accordingly,
$\mathcal I_s=\{\mathrm{LS},\mathrm{GS}\}$ and
$\mathcal I_a=\{\mathrm{LA},\mathrm{GA}\}$. These defaults are shared across
all datasets rather than tuned separately for each benchmark. Power iteration
stops when the $\ell_1$ change falls below $10^{-9}$ or after 100 iterations.
Table~\ref{tab:app-configurations} lists the remaining settings; $g_0$ is the
initial attribute-branch contribution of the node-wise gate and does not
constrain its learned node-specific values.
Gated fusion has also been explored in heterogeneous
graph learning~\citep{Wang2026GFork}.
 All configurations are fixed over
seeds $\{0,1,2,3,4\}$.

\begin{table*}[!t]
\centering
\caption{Dataset-specific configurations of \ourname{}. ``--'' indicates
that truncated SVD is not applied to the encoder input.}
\label{tab:app-configurations}
\setlength{\tabcolsep}{5.0pt}
\renewcommand{\arraystretch}{1.08}
\begin{tabular}{lccccccccc}
\toprule
Dataset & Epochs & $g_0$ & $\lambda_{\mathrm{hncut}}$
& $\lambda_{\mathrm{kl}}$ & $\lambda_{\mathrm{ctr}}$
& Warm-up & Ramp & SVD dim. \\
\midrule
Cora        & 40  & 0.43 & 0.015 & 0.100 & 0.20 & 10 & 30 & -- \\
CiteSeer    & 80  & 0.80 & 0.100 & 0.100 & 0.10 & 0  & 5  & 32  \\
MovieLens   & 40  & 0.75 & 0.060 & 0.002 & 0.20 & 0  & 10 & --  \\
Flickr      & 120 & 0.60 & 0.120 & 0.050 & 0.15 & 20 & 30 & 256 \\
BlogCatalog & 120 & 0.75 & 0.040 & 0.100 & 0.20 & 15 & 30 & -- \\
\bottomrule
\end{tabular}
\end{table*}

\section{Training Procedure and Complexity}
\label{app:training-procedure}

\subsection{Training Procedure}
\label{app:training}
Algorithm~\ref{alg:hosafc} summarizes the complete optimization and
inference pipeline of \ourname{}. Before neural training, the method constructs
the structural and attribute transition operators from the original bipartite
interactions and target-side attributes, and precomputes the sparse outgoing
and incoming higher-order relation profiles for all prescribed
$(\alpha_m,\beta_m)$ settings. These profiles form the fixed relation bank used
throughout optimization. At each epoch, two confidence-guided perturbations are
independently sampled from the relation bank and processed by the structure-
and attribute-dominant encoders. The resulting branch representations are
fused at the node level, converted into shared-prototype assignments, and used
to estimate node reliability and evaluate the branch-aware higher-order cut
objective. The two perturbed views further provide the fused representations
for contrastive learning and the averaged assignments for KL-based sharpening.
All trainable parameters are then updated jointly using the objective in
Eq.~(20) of the main paper, with the scheduled coefficient for
$\mathcal L_{\mathrm{hncut}}$. After optimization, stochastic perturbation is
disabled and a deterministic forward pass produces the final representation
$\mathbf Z$ and soft assignments $\mathbf Q$. Following the evaluation protocol
in the main paper, KMeans is applied to $\mathbf Z$ with $K$ clusters to obtain
the final labels $\widehat{\mathbf y}$; the soft assignments are used to guide
training rather than to replace this inference step.

\begin{algorithm}[t]\small
\caption{Training and inference procedure of \ourname{}}
\label{alg:hosafc}
\begin{algorithmic}[1]
\REQUIRE Attributed bipartite graph
$\mathcal G=(\mathcal U,\mathcal V,\mathcal E,\mathbf X_{\mathcal U})$,
cluster number $K$, profiles $\{(\alpha_m,\beta_m)\}_{m=1}^{M}$,
relation budget $s$, epoch budget $T$.
\ENSURE Fused representation $\mathbf Z$, soft assignments $\mathbf Q$, and
cluster labels $\widehat{\mathbf y}$.
\STATE Construct the implicit structural and attribute transitions
$\mathbf P_s$ and $\mathbf P_a$.
\FOR{$m=1,\ldots,M$}
    \STATE Compute restart diffusion $\mathbf M_{\alpha_m,\beta_m}$,
  apply the dataset-specific
self-relation policy, retain row-wise Top-$s$, and normalize.
    \STATE Form outgoing and incoming operators
    $\mathbf S_m^{\mathrm{out}}$ and $\mathbf S_m^{\mathrm{in}}$.
\ENDFOR
\STATE Build encoder inputs $\mathbf X^a$ and $\mathbf X^s$; initialize the
encoders, fusion gate, and shared prototypes.
\FOR{$e=1,\ldots,T$}
    \STATE Independently sample two confidence-guided perturbed
    relation views
    $\widetilde{\mathcal S}^{(1)}$ and
    $\widetilde{\mathcal S}^{(2)}$.

    \FOR{$v=1,2$}
        \STATE Encode the structure- and attribute-dominant relations
        in $\widetilde{\mathcal S}^{(v)}$ to obtain
        $\mathbf Z^{s,(v)}$ and $\mathbf Z^{a,(v)}$.

        \STATE Apply node-wise fusion to obtain
        $\mathbf Z^{(v)}$.

        \STATE Compute the shared-prototype assignments
        $\mathbf Q^{(v)}$, $\mathbf Q^{s,(v)}$, and
        $\mathbf Q^{a,(v)}$.

        \STATE Compute node reliability $\mathbf r^{(v)}$ from
        relation confidence and cross-branch assignment agreement.

        \STATE Evaluate the view-specific cut loss
        $\mathcal L_{\mathrm{hncut}}^{(v)}$.
    \ENDFOR

    \STATE Compute $\mathcal L_{\mathrm{ctr}}$ from
    $\mathbf Z^{(1)}$ and $\mathbf Z^{(2)}$.

    \STATE Average $\mathbf Q^{(1)}$ and $\mathbf Q^{(2)}$ to form
    the detached sharpening target, and compute
    $\mathcal L_{\mathrm{kl}}$ over both views.

    \STATE Set
    $\mathcal L_{\mathrm{hncut}}
    =\frac{1}{2}\sum_{v=1}^{2}
    \mathcal L_{\mathrm{hncut}}^{(v)}$.

\STATE Update all trainable parameters using the total objective
in Eq.~(20) of the main paper, with the scheduled HNcut
coefficient.
\STATE Evaluate KMeans on the deterministic representation
and retain the four metrics at the highest-ACC epoch.
\ENDFOR
\STATE Run a deterministic forward pass to obtain the final $\mathbf Z$ and
$\mathbf Q$.
\STATE Apply KMeans to $\mathbf Z$ with $K$ clusters to obtain
$\widehat{\mathbf y}$.
\RETURN $\mathbf Z$, $\mathbf Q$, and $\widehat{\mathbf y}$.
\end{algorithmic}
\end{algorithm}

\subsection{Complexity Analysis}
\label{app:complexity}
Let $n=|\mathcal U|$ and $m=|\mathcal V|$, and let
$e_s=\operatorname{nnz}(\mathbf B)$ and
$e_a=\operatorname{nnz}(\mathbf X_{\mathcal U})$ denote the numbers of
structural interactions and nonzero attribute associations. We use $M$ for the
number of relation profiles, $s$ for the retained relations per row, and
$\bar L$ for the average number of implicit power iterations. The encoder
input, hidden, and output dimensions are $d_x$, $h$, and $d_z$; $K$ is the
cluster number, $h_g$ is the gate hidden dimension, and $T$ is the number of training epochs.

\paragraph{Relation-bank construction.}
The structural and attribute transitions are applied implicitly through
successive sparse multiplications with $\mathbf B^\top,\mathbf B$ and
$\mathbf X_{\mathcal U}^\top,\mathbf X_{\mathcal U}$, respectively, without
materializing dense target-side transition matrices. One mixed transition for
one source and one profile costs $\mathcal O(e_s+e_a)$; averaging $\bar L$
iterations over all $n$ sources and $M$ profiles costs
$\mathcal O(Mn\bar L(e_s+e_a))$. Row-wise Top-$s$ selection adds expected
$\mathcal O(Mn(n+s\log s))$ time, giving the complete one-time cost
\begin{equation}
\mathcal C_{\mathrm{bank}}
=\mathcal O\!\left(Mn\left[\bar L(e_s+e_a)+n+s\log s\right]\right).
\label{eq:app-bank-cost}
\end{equation}
Each outgoing profile contains at most $ns$ nonzero entries, and the incoming
profile has the same order. Omitting constant factors, the stored relation bank
therefore requires $\mathcal O(Mns)$ space; including the sparse inputs and a
source batch of size $b_g$, construction memory is
$\mathcal O(e_s+e_a+Mns+b_gn)$. Thus, the implementation avoids quadratic
relation storage, although all-source construction remains quadratic in $n$
when $e_s+e_a=\mathcal O(n)$ and $\bar L$ is bounded. When truncated SVD maps
the attributes from $d_a$ to $d_x$, sparse randomized SVD has approximate cost
$\mathcal O(qe_ad_x+(n+d_a)d_x^2)$ for $q$ power iterations. The structural
encoder input $\mathbf X^s=\mathbf P_s\mathbf X^a$ is computed through
$\mathbf B^\top\mathbf X^a$ followed by multiplication with $\mathbf B$ and
degree normalization, requiring $\mathcal O(e_sd_x)$ time without explicitly
forming $\mathbf B\mathbf B^\top$.

\paragraph{Training and inference.}
Although the relation bank is stored sparsely, the dual-branch encoder
constructs dense target-side relation operators for view aggregation and
bidirectional propagation. The corresponding encoder cost is
$\mathcal O(Mn^2(d_x+h)+nd_xh+nhd_z)$, while relation aggregation,
confidence estimation, and perturbation incur $\mathcal O(Mn^2)$ operations.
The node-wise gate and prototype assignments require
$\mathcal O(nd_zh_g)$ and $\mathcal O(nKd_z)$, respectively.
The higher-order cut objective costs
$\mathcal O(Mn^2K+nK^2+K^3)$, KL self-training costs $\mathcal O(nK)$,
and exact symmetric contrastive learning costs $\mathcal O(n^2d_z)$.
The resulting per-epoch complexity is
\begin{equation}
\begin{aligned}
\mathcal C_{\mathrm{epoch}}=\mathcal O\Big(&Mn^2(d_x+h+K)+n^2d_z\\[-2pt]
&+n(d_xh+hd_z+Kd_z+K^2+d_zh_g)+K^3\Big).
\end{aligned}
\label{eq:app-epoch-time}
\end{equation}
The total optimization cost is $\mathcal O(T\mathcal C_{\mathrm{epoch}})$.
In addition to the sparse relation-bank storage, dense relation operators
and all-pairs contrastive logits contribute quadratic working memory.
The principal training-memory requirement is therefore
\begin{equation}
\mathcal S_{\mathrm{train}}
=\mathcal O\!\left(Mn^2+n(d_x+h+d_z+K)+|\Theta|\right),
\label{eq:app-training-memory}
\end{equation}
where $|\Theta|$ denotes the number of trainable parameters.
During inference, stochastic perturbation and training losses are disabled,
while deterministic relation propagation retains the dense-operator cost
$\mathcal O(Mn^2(d_x+h)+nd_xh+nhd_z+nd_zh_g+nKd_z)$.
The final KMeans step adds $\mathcal O(I_{\mathrm{km}}nKd_z)$ for
$I_{\mathrm{km}}$ iterations. With fixed representation dimensions and
relation profiles, the dense encoder has quadratic dependence on the
number of target nodes. When KMeans is additionally evaluated at each
training epoch, its cumulative cost is
$\mathcal O(TI_{\mathrm{km}}nKd_z)$.

\section{Additional Experiments}
\label{app:additional-experiments}
This section consolidates the complete numerical results underlying the
main-text experiments and reports further analyses of stability, relation
composition, directional modeling, cut formulation, efficiency, and
scalability. Unless stated otherwise, all variants use the same five seeds
$\{0,1,2,3,4\}$; the Top-$s$ study is the only seed-0 diagnostic experiment.

\subsection{Ablation Studies}
\label{app:objective-ablation}
Table~\ref{tab:app-objective-ablation} reports the complete four-metric
ablation for the three training objectives. The layout lists the Full model
once per dataset and avoids repeating the same reference values for every
removed term. Removing $\mathcal L_{\mathrm{hncut}}$ causes consistent but
moderate losses, confirming that explicit cut supervision contributes beyond
higher-order propagation. Removing $\mathcal L_{\mathrm{ctr}}$ produces the
largest degradation on Flickr and BlogCatalog, while removing
$\mathcal L_{\mathrm{kl}}$ also substantially reduces their ARI and F1. The
three terms therefore operate at complementary levels: cross-view
representation consistency, assignment refinement, and global cluster
association.

\begin{table}[!tbp]
\centering
\caption{Five-seed mean results for the three objective ablations. Full is
reported once for each dataset; all remaining settings are unchanged.}
\label{tab:app-objective-ablation}
\scriptsize
\setlength{\tabcolsep}{3.3pt}
\renewcommand{\arraystretch}{1.02}
\begin{tabular}{@{}llcccc@{}}
\toprule
Dataset & Variant & ACC & NMI & ARI & F1 \\
\midrule
\multirow{4}{*}{Cora}
& Full & \textbf{0.6944} & \textbf{0.5061} & \textbf{0.4482} & \textbf{0.6718} \\
& w/o $\mathcal L_{\mathrm{hncut}}$ & 0.6750 & 0.4806 & 0.4180 & 0.6512 \\
& w/o $\mathcal L_{\mathrm{ctr}}$   & 0.6238 & 0.4382 & 0.3636 & 0.5617 \\
& w/o $\mathcal L_{\mathrm{kl}}$    & 0.6711 & 0.4814 & 0.4159 & 0.6449 \\
\midrule
\multirow{4}{*}{CiteSeer}
& Full & \textbf{0.6474} & \textbf{0.3759} & \textbf{0.4016} & \textbf{0.6043} \\
& w/o $\mathcal L_{\mathrm{hncut}}$ & 0.6286 & 0.3523 & 0.3705 & 0.5830 \\
& w/o $\mathcal L_{\mathrm{ctr}}$   & 0.5966 & 0.3523 & 0.3527 & 0.5524 \\
& w/o $\mathcal L_{\mathrm{kl}}$    & 0.6238 & 0.3411 & 0.3726 & 0.5807 \\
\midrule
\multirow{4}{*}{MovieLens}
& Full & \textbf{0.9106} & \textbf{0.9306} & \textbf{0.8734} & \textbf{0.8776} \\
& w/o $\mathcal L_{\mathrm{hncut}}$ & 0.8903 & 0.9153 & 0.8565 & 0.8532 \\
& w/o $\mathcal L_{\mathrm{ctr}}$   & 0.8891 & 0.9150 & 0.8445 & 0.8423 \\
& w/o $\mathcal L_{\mathrm{kl}}$    & 0.8912 & 0.9108 & 0.8415 & 0.8426 \\
\midrule
\multirow{4}{*}{Flickr}
& Full & \textbf{0.7280} & \textbf{0.5588} & \textbf{0.5048} & \textbf{0.7316} \\
& w/o $\mathcal L_{\mathrm{hncut}}$ & 0.6454 & 0.4674 & 0.4159 & 0.6282 \\
& w/o $\mathcal L_{\mathrm{ctr}}$   & 0.3231 & 0.1547 & 0.0937 & 0.3225 \\
& w/o $\mathcal L_{\mathrm{kl}}$    & 0.4724 & 0.2987 & 0.2202 & 0.4603 \\
\midrule
\multirow{4}{*}{BlogCatalog}
& Full & \textbf{0.8712} & \textbf{0.7113} & \textbf{0.7190} & \textbf{0.8720} \\
& w/o $\mathcal L_{\mathrm{hncut}}$ & 0.8212 & 0.6370 & 0.6203 & 0.8237 \\
& w/o $\mathcal L_{\mathrm{ctr}}$   & 0.2334 & 0.0299 & 0.0187 & 0.2210 \\
& w/o $\mathcal L_{\mathrm{kl}}$    & 0.7115 & 0.5093 & 0.4730 & 0.7149 \\
\bottomrule
\end{tabular}
\end{table}

Besides, Table~\ref{tab:app-branch-gate} further gives the complete four-metric results for
the architectural variants of the dual-branch encoder and fusion gate. The
single-branch comparisons reveal that structural and attribute information
are not uniformly useful across datasets. Cora remains relatively competitive
with structural evidence alone, whereas MovieLens, Flickr, and BlogCatalog
rely much more strongly on the attribute branch. CiteSeer also benefits from
attribute information, although its full result still requires the
complementary structural pathway. The fixed-gate variant is inferior to the
complete model on every dataset and metric, separating the benefit of simply
combining two branches from that of adapting their contributions at the node
level. A single graph-wide coefficient can encode a dataset-level tendency,
but it cannot account for nodes whose structural neighborhoods and attribute
semantics differ in reliability. The complete model addresses this
heterogeneity while preserving the complementary information extracted by
both branches.

\begin{table}[!tbp]
\centering
\caption{Five-seed mean ablation results for dual-branch encoding and adaptive fusion.}
\label{tab:app-branch-gate}
\scriptsize
\setlength{\tabcolsep}{3.3pt}
\renewcommand{\arraystretch}{1.02}
\begin{tabular}{@{}llcccc@{}}
\toprule
Dataset & Variant & ACC & NMI & ARI & F1 \\
\midrule
\multirow{4}{*}{Cora}
& Full            & 0.6944 & 0.5061 & 0.4482 & 0.6718 \\
& Fixed gate      & 0.6682 & 0.4608 & 0.4357 & 0.6593 \\
& Attribute only  & 0.5274 & 0.3552 & 0.2818 & 0.4885 \\
& Structure only  & 0.6744 & 0.4843 & 0.4246 & 0.6546 \\
\midrule
\multirow{4}{*}{CiteSeer}
& Full            & 0.6474 & 0.3759 & 0.4016 & 0.6043 \\
& Fixed gate      & 0.5521 & 0.2438 & 0.2682 & 0.5011 \\
& Attribute only  & 0.6278 & 0.3589 & 0.3764 & 0.5822 \\
& Structure only  & 0.5238 & 0.2046 & 0.2149 & 0.4803 \\
\midrule
\multirow{4}{*}{MovieLens}
& Full            & 0.9106 & 0.9306 & 0.8734 & 0.8776 \\
& Fixed gate      & 0.8856 & 0.9134 & 0.8560 & 0.8303 \\
& Attribute only  & 0.8851 & 0.9177 & 0.8416 & 0.8486 \\
& Structure only  & 0.1240 & 0.0281 & 0.0054 & 0.0778 \\
\midrule
\multirow{4}{*}{Flickr}
& Full            & 0.7280 & 0.5588 & 0.5048 & 0.7316 \\
& Fixed gate      & 0.6951 & 0.5259 & 0.4757 & 0.7026 \\
& Attribute only  & 0.7057 & 0.5399 & 0.4837 & 0.7156 \\
& Structure only  & 0.3839 & 0.2420 & 0.1701 & 0.3362 \\
\midrule
\multirow{4}{*}{BlogCatalog}
& Full            & 0.8712 & 0.7113 & 0.7190 & 0.8720 \\
& Fixed gate      & 0.7831 & 0.5935 & 0.5795 & 0.7777 \\
& Attribute only  & 0.7000 & 0.4888 & 0.4570 & 0.7017 \\
& Structure only  & 0.4459 & 0.2863 & 0.2378 & 0.4140 \\
\bottomrule
\end{tabular}
\end{table}

\begin{figure*}[!t]
\centering
\includegraphics[width=0.78\textwidth]{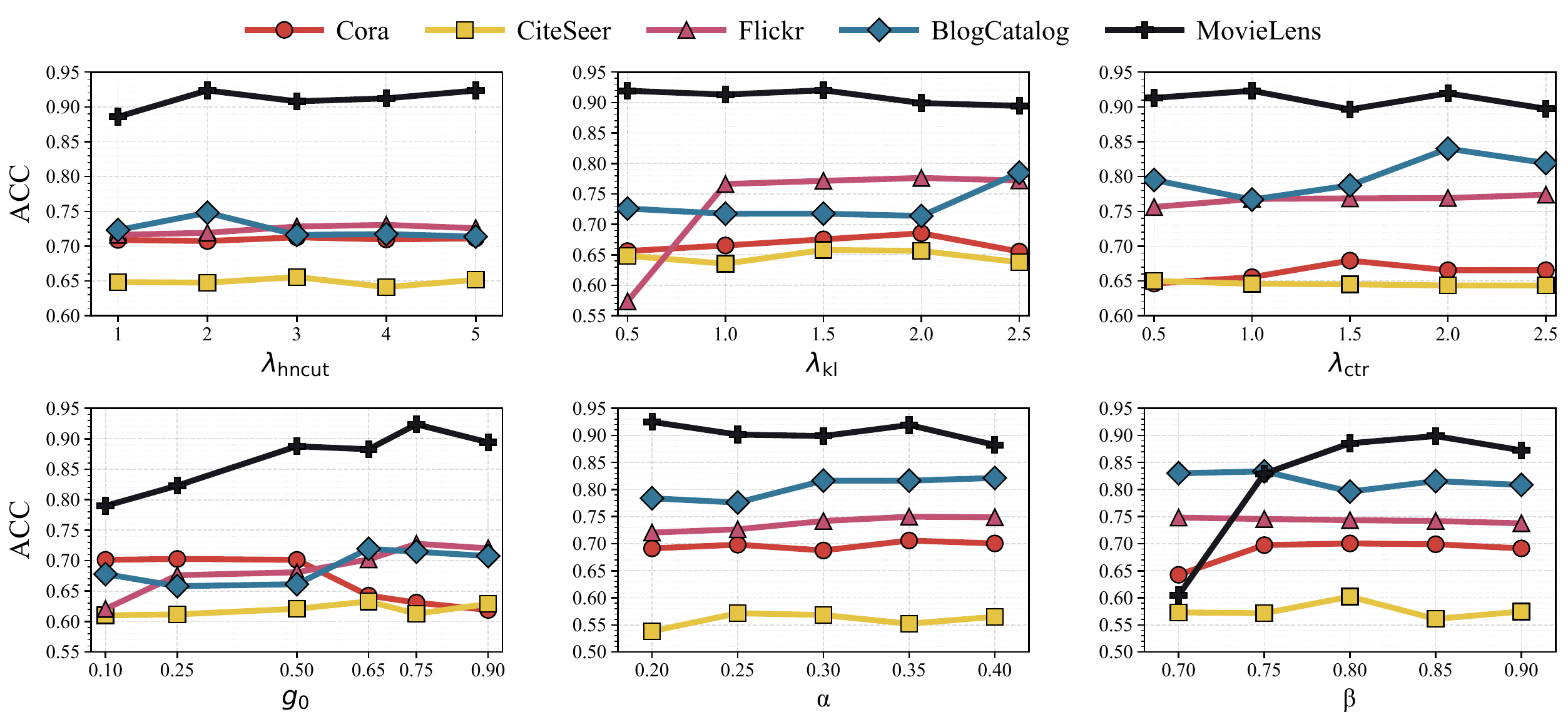}
\caption{Complete ACC sensitivity results for six parameters on five datasets.}
\label{fig:app-param-acc}
\end{figure*}

\begin{figure*}[!t]
\centering
\includegraphics[width=0.78\textwidth]{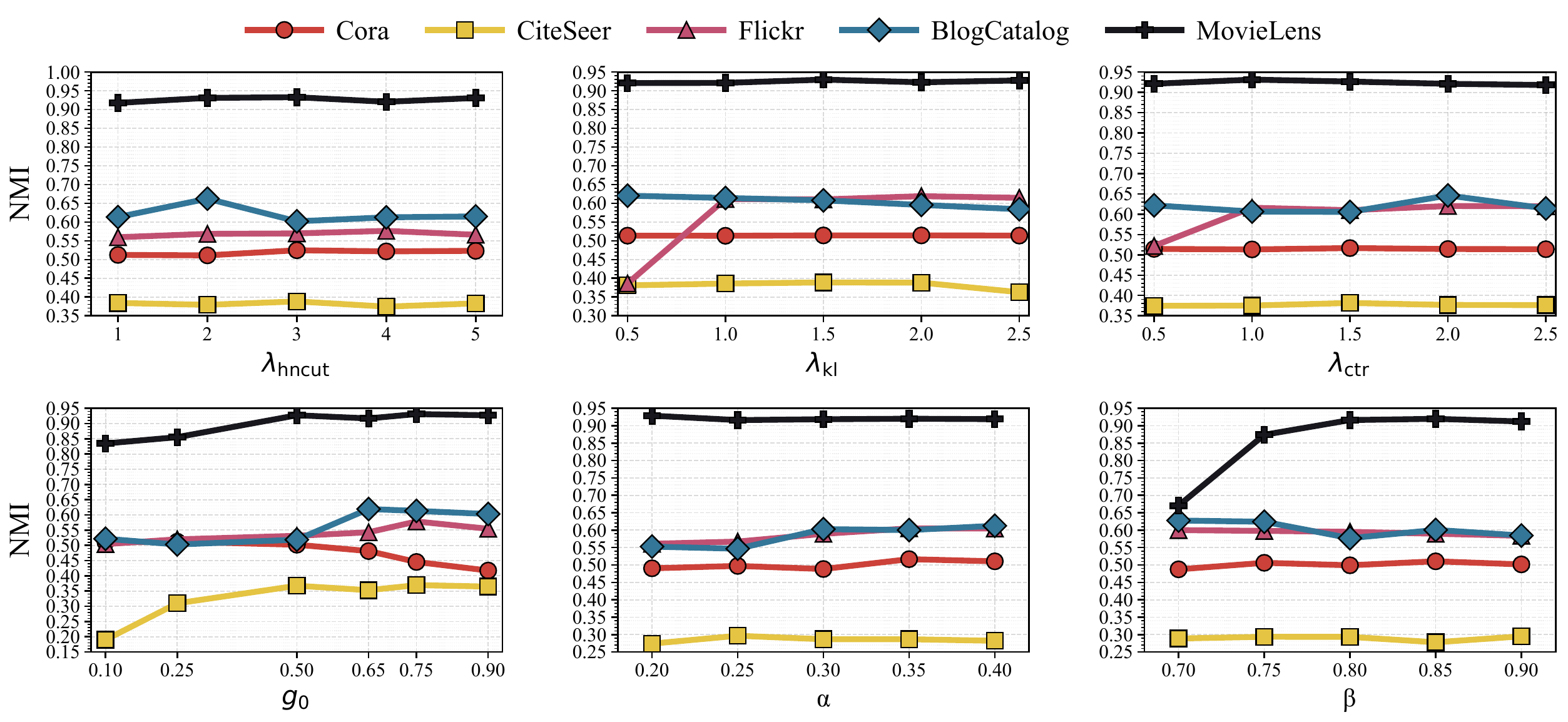}
\caption{Complete NMI sensitivity results for six parameters on five datasets.}
\label{fig:app-param-nmi}
\end{figure*}

\begin{figure*}[!t]
\centering
\includegraphics[width=0.78\textwidth]{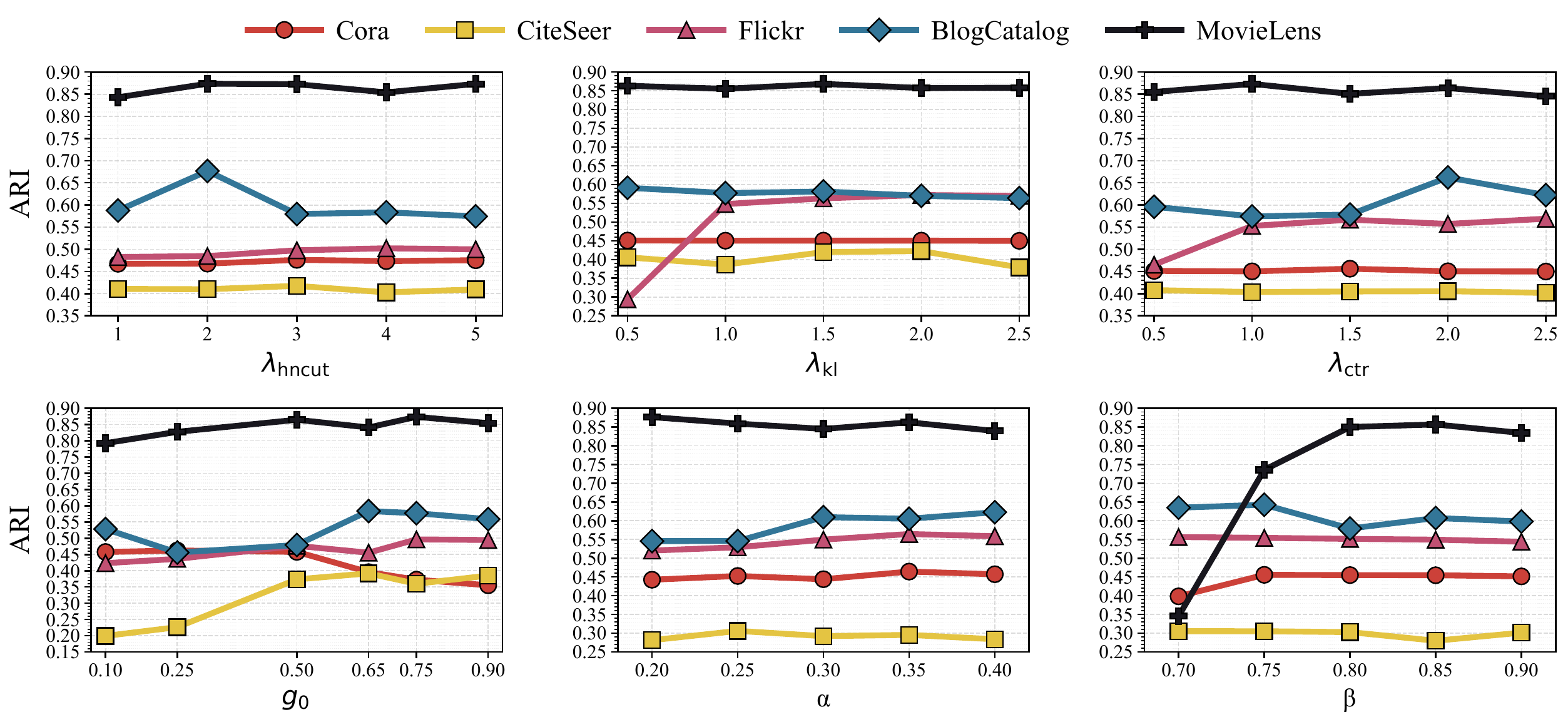}
\caption{Complete ARI sensitivity results for six parameters on five datasets.}
\label{fig:app-param-ari}
\end{figure*}

\begin{figure*}[!t]
\centering
\includegraphics[width=0.78\textwidth]{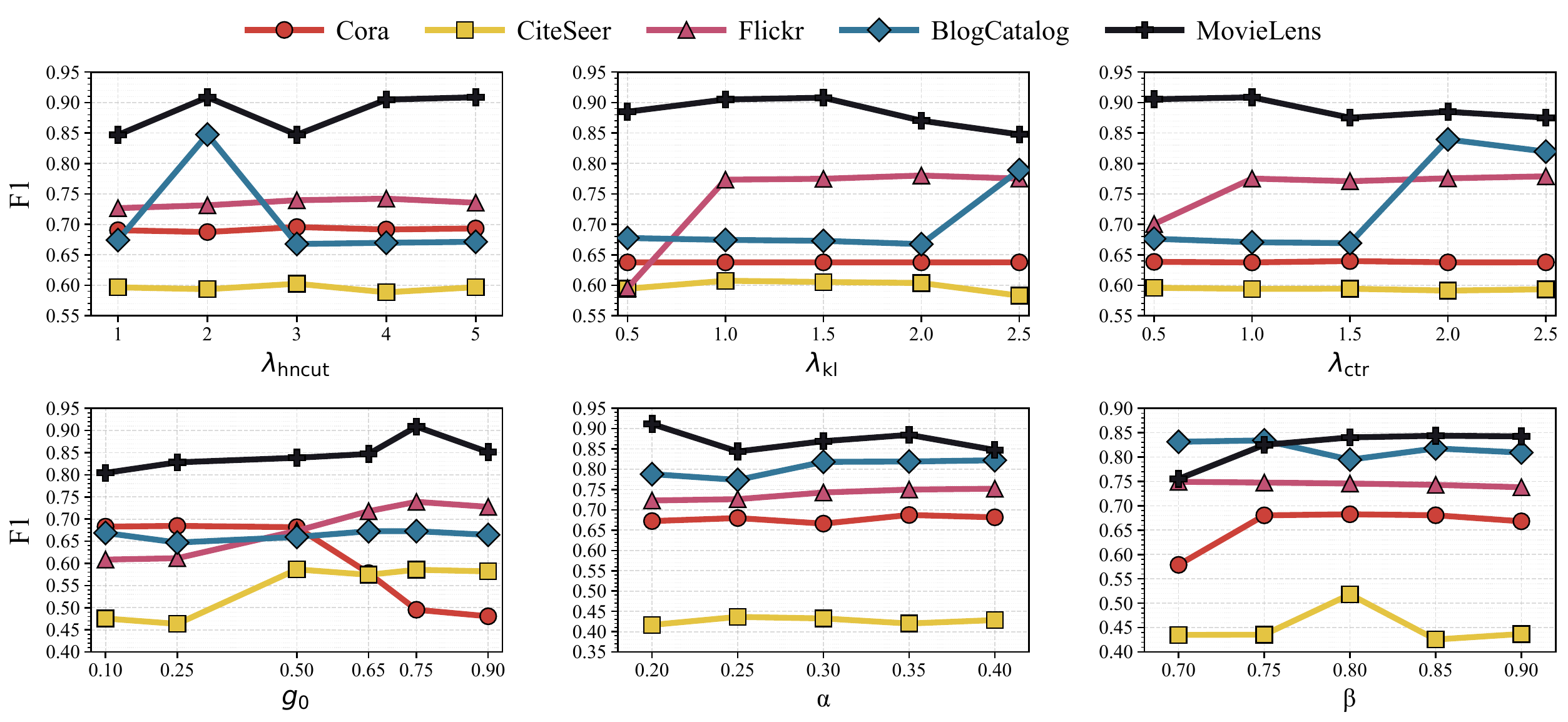}
\caption{Complete macro-F1 sensitivity results for six parameters on five datasets.}
\label{fig:app-param-f1}
\end{figure*}

\subsection{Sensitivity Analyses}
\label{app:extended-parameters}
Figures~\ref{fig:app-param-acc}--\ref{fig:app-param-f1} report
complete five-seed sensitivity results for ACC, NMI, ARI, and macro-F1. We examine
$\lambda_{\mathrm{hncut}}$, $\lambda_{\mathrm{kl}}$,
$\lambda_{\mathrm{ctr}}$, fusion initialization $g_0$, $\alpha$, and
$\beta$. For $\lambda_{\mathrm{hncut}}$, the horizontal indices correspond to
the dataset-specific candidates stated in the experimental configuration. For
$\lambda_{\mathrm{kl}}$ and $\lambda_{\mathrm{ctr}}$, the horizontal axis
shows a multiplier of the default dataset-specific coefficient; the remaining
axes use the actual parameter values.The complete results exhibit three consistent patterns. First, the cut,
contrastive, and KL coefficients are effective over moderate intervals, but
larger coefficients do not monotonically improve clustering. The three terms
therefore act as complementary sources of supervision rather than objectives
that should dominate optimization individually. Second, the responses to
$\alpha$ and $\beta$ vary across datasets, consistent with their roles in
controlling propagation range and structural--attribute composition. Most
curves remain competitive over nontrivial intervals rather than exhibiting a
single isolated optimum. These responses indicate that dataset-specific
adjustment of $\alpha$ and $\beta$ may provide further gains when additional
tuning is permitted. Nevertheless, the submitted model adopts the common
four-profile configuration in Eq.~\eqref{eq:app-profile-config} across all
datasets to maintain a uniform evaluation protocol. Third, $g_0$ controls only
the initial evidence allocation. Cora favors a more structure-oriented
initialization, whereas MovieLens, Flickr, and BlogCatalog generally benefit
from a larger initial attribute contribution; the learned node-wise gate
subsequently refines this initial preference. NMI, ARI, and macro-F1 exhibit
trends consistent with the ACC analysis.

\paragraph{Top-$s$ relation sparsity.}
\label{app:top-s-sensitivity}
We further vary the number $s$ of retained relations per row over
$\{32,64,128,256\}$ while keeping the remaining dataset-specific settings
fixed. Table~\ref{tab:app-top-s} reports seed-0 diagnostic results; these runs
analyze relation sparsity and do not replace the five-seed main comparison.
For $s=128$, we use the corresponding seed-0 Full run with the
official relation bank used by the submitted model.
The effect of $s$ remains dataset dependent. The default $s=128$ gives the
strongest seed-0 results on Cora, CiteSeer, Flickr, and BlogCatalog, indicating
that these datasets benefit from a moderate relation budget that balances
coverage and noise suppression. MovieLens instead favors the more compact
$s=32$ support, suggesting that its dense interaction structure already
provides sufficient local evidence and is more sensitive to weak long-range
relations. We therefore use $s=128$ as a unified practical setting rather than
claiming that it is optimal for every dataset.
\begin{table}[!b]
\centering
\caption{Sensitivity to the number $s$ of retained higher-order relations per
target node. All entries are seed-0 diagnostic results. The best result for
each dataset and metric is in bold.}
\label{tab:app-top-s}
\footnotesize
\setlength{\tabcolsep}{3.6pt}
\renewcommand{\arraystretch}{1.03}
\begin{tabular}{@{}lc|cccc@{}}
\toprule
Dataset & $s$ & ACC & NMI & ARI & F1 \\
\midrule
\multirow{4}{*}{Cora}
& 32  & 0.6639 & 0.5094 & 0.4554 & 0.6324 \\
& 64  & 0.6623 & 0.5087 & 0.4523 & 0.6312 \\
& 128 & \textbf{0.7096} & \textbf{0.5217} & \textbf{0.4734} & \textbf{0.6916} \\
& 256 & 0.6288 & 0.5048 & 0.4019 & 0.5444 \\
\midrule
\multirow{4}{*}{CiteSeer}
& 32  & 0.6047 & 0.2920 & 0.3121 & 0.5167 \\
& 64  & 0.6039 & 0.2964 & 0.3059 & 0.5187 \\
& 128 & \textbf{0.6564} & \textbf{0.3941} & \textbf{0.4221} & \textbf{0.6029} \\
& 256 & 0.5481 & 0.2790 & 0.2938 & 0.4157 \\
\midrule
\multirow{4}{*}{MovieLens}
& 32  & \textbf{0.9373} & \textbf{0.9705} & \textbf{0.9340} & \textbf{0.9253} \\
& 64  & 0.8947 & 0.9158 & 0.8469 & 0.8796 \\
& 128 & 0.8988 & 0.9149 & 0.8453 & 0.8726 \\
& 256 & 0.9088 & 0.9177 & 0.8620 & 0.8537 \\
\midrule
\multirow{4}{*}{Flickr}
& 32  & 0.5067 & 0.3413 & 0.2890 & 0.4769 \\
& 64  & 0.7070 & 0.5487 & 0.5014 & 0.7130 \\
& 128 & \textbf{0.7765} & \textbf{0.6211} & \textbf{0.5693} & \textbf{0.7807} \\
& 256 & 0.7379 & 0.5986 & 0.5539 & 0.7361 \\
\midrule
\multirow{4}{*}{BlogCatalog}
& 32  & 0.5770 & 0.4155 & 0.3719 & 0.5729 \\
& 64  & 0.7635 & 0.5386 & 0.5069 & 0.7704 \\
& 128 & \textbf{0.8689} & \textbf{0.7104} & \textbf{0.7139} & \textbf{0.8706} \\
& 256 & 0.7902 & 0.5820 & 0.5552 & 0.7956 \\
\bottomrule
\end{tabular}
\end{table}

\begin{figure*}[!t]
\centering
\includegraphics[width=0.94\textwidth]{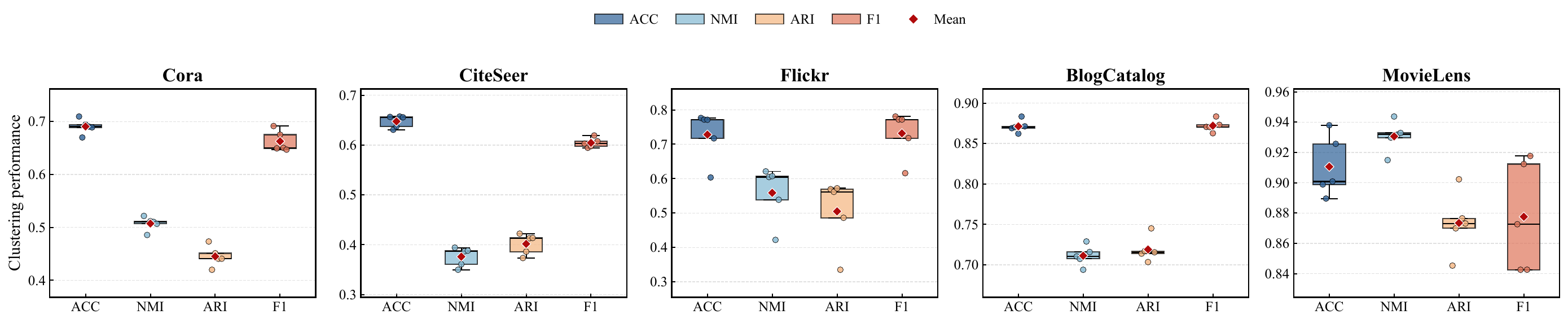}
\caption{Five-seed stability of \ourname{} on the five datasets. Markers show
the mean and error bars show one standard deviation.}
\label{fig:app-seed-stability}
\end{figure*}

\subsection{Stability and Relation Analyses}
\label{app:seed-stability}
To determine whether the reported performance is sensitive to model
initialization, we repeat the complete training procedure using five random
seeds and report the mean and standard deviation in
Table~\ref{tab:app-seed-stability}; Figure~\ref{fig:app-seed-stability}
visualizes the corresponding variation across datasets and metrics. The
relation bank, dataset-specific
configuration, stopping criterion, and evaluation protocol are kept unchanged
across seeds. Cora, CiteSeer, MovieLens, and BlogCatalog exhibit comparatively
small deviations on most metrics; in particular, their ACC standard deviations
remain below $0.019$, and BlogCatalog has standard deviations below $0.014$
for all four metrics. Flickr shows visibly larger variation, especially in NMI
and ARI, and is therefore more sensitive to initialization and optimization.
Reporting the remaining ablations over the same five seeds prevents this
variability from being conflated with component effects, while also making the
larger uncertainty on Flickr explicit.

\begin{table*}[!b]
\centering
\caption{Clustering performance of \ourname{} over five random seeds.}
\label{tab:app-seed-stability}
\setlength{\tabcolsep}{8pt}
\renewcommand{\arraystretch}{1.08}
\begin{tabular}{lcccc}
\toprule
Dataset & ACC & NMI & ARI & F1 \\
\midrule
Cora        & $0.694360\pm0.008797$ & $0.506114\pm0.012368$ & $0.448219\pm0.014678$ & $0.671824\pm0.013779$ \\
CiteSeer    & $0.647373\pm0.011288$ & $0.375900\pm0.017408$ & $0.401585\pm0.018675$ & $0.604342\pm0.008662$ \\
MovieLens   & $0.910563\pm0.018160$ & $0.930600\pm0.009209$ & $0.873435\pm0.018131$ & $0.877561\pm0.032509$ \\
Flickr      & $0.727979\pm0.065979$ & $0.558770\pm0.074142$ & $0.504839\pm0.090571$ & $0.731643\pm0.061999$ \\
BlogCatalog & $0.871209\pm0.006857$ & $0.711346\pm0.011392$ & $0.719033\pm0.013896$ & $0.872035\pm0.006668$ \\
\bottomrule
\end{tabular}
\end{table*}

\begin{figure}[!tbp]
\centering
\includegraphics[width=0.94\columnwidth]{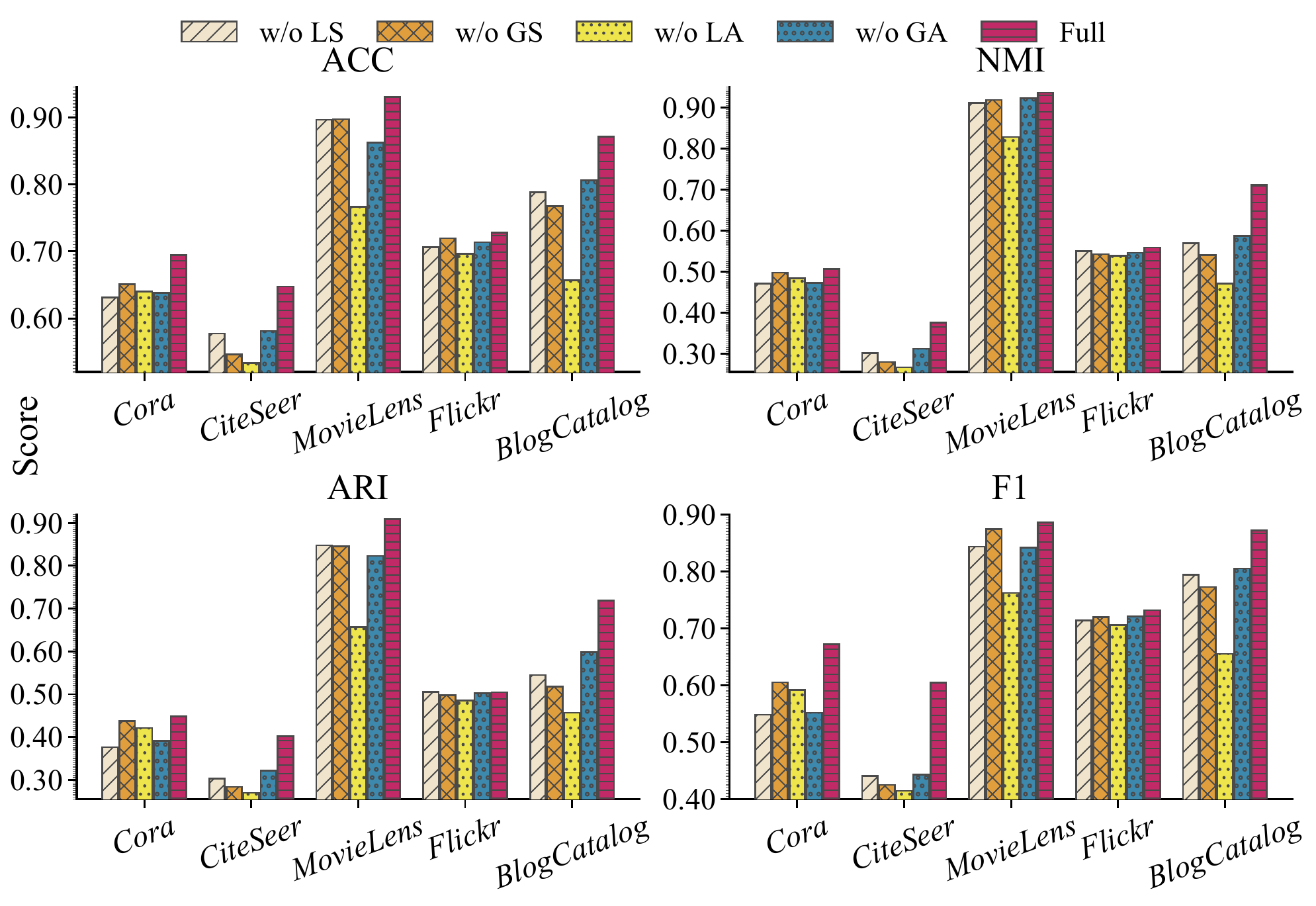}
\caption{Effects of removing the local-structure (LS), global-structure (GS),
local-attribute (LA), and global-attribute (GA) relation views. All entries are means over five random seeds.}
\label{fig:app-view-ablation}
\end{figure}

\paragraph{Individual relation views.}
\label{app:view-ablation}
The relation bank contains four complementary profiles: local structure (LS),
global structure (GS), local attribute (LA), and global attribute (GA).
Figure~\ref{fig:app-view-ablation} removes one profile at a time while
retaining the remaining three. Performance usually decreases after removing
a view, although the magnitude varies across datasets. MovieLens and
BlogCatalog are especially sensitive to the attribute profiles, particularly
LA, whereas CiteSeer depends substantially on both structural and attribute
views. Cora shows smaller NMI changes for some removals, indicating partial
redundancy for a specific metric rather than the absence of a view
contribution. More broadly, the ACC and F1 results favor the complete
four-view bank: local and global profiles cover different propagation ranges,
while structure- and attribute-dominant profiles emphasize complementary
evidence. Since all variants are evaluated over five seeds, these differences
are not attributable to a single favorable initialization.

\begin{figure}[!tbp]
\centering
\includegraphics[width=0.94\columnwidth]{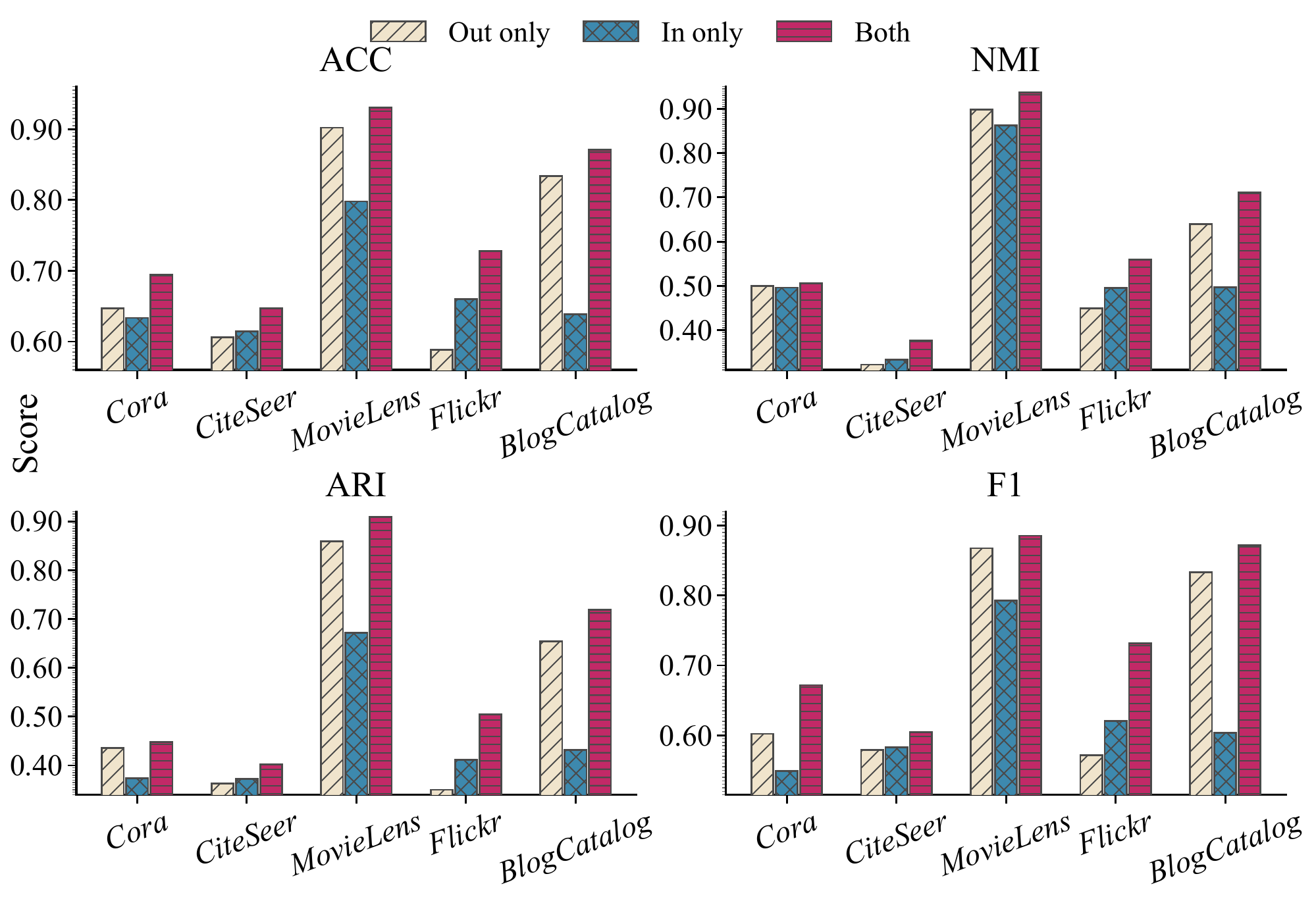}
\caption{Effects of outgoing-only, incoming-only, and bidirectional relation
operators. All entries are means over five random seeds.}
\label{fig:app-direction-ablation}
\end{figure}

\paragraph{Directional relation modeling.}
\label{app:direction-ablation}
Figure~\ref{fig:app-direction-ablation} compares outgoing-only,
incoming-only, and bidirectional relation modeling. The outgoing operator
represents the neighbors selected by each target node after row-wise Top-$s$
sparsification, whereas the incoming operator records the support that the
node receives from other target nodes. Their roles are therefore related but
not equivalent. Using both directions yields the strongest overall
performance, with particularly clear gains on MovieLens, Flickr, and
BlogCatalog. The better single direction varies by dataset: incoming relations
are more competitive on CiteSeer and Flickr, whereas outgoing relations are
stronger on Cora, MovieLens, and BlogCatalog. This variation explains why
premature symmetrization is undesirable and supports the proposed strategy of
encoding the two directional operators separately before combining their
representations. The comparison is averaged over five random seeds.

\subsection{Cut Formulation and Node Reliability}
\label{app:cut-comparison}
This controlled comparison keeps the relation bank, encoder, fusion mechanism,
optimization schedule, and auxiliary losses unchanged. We compare four
variants: no cut guidance; conventional NCut on a single induced target-side
affinity; the proposed branch-aware HNcut with uniform node weights $r_i=1$;
and the complete reliability-weighted HNcut. Together, these variants isolate
the effects of introducing generic cut guidance, preserving branch-specific
higher-order affinities, and adapting node contributions through learned
reliability. Table~\ref{tab:app-cut-comparison} reports five-seed means.
Conventional NCut is not consistently beneficial: it improves all metrics on
CiteSeer and Flickr but degrades most metrics on MovieLens and BlogCatalog.
The full objective achieves the best result in all 20 dataset--metric
comparisons. Replacing the learned reliability with $r_i=1$ reduces ACC, NMI,
ARI, and F1 by 10.48, 8.02, 12.25, and 10.20 percentage points on average,
respectively. Moreover, the uniform-reliability variant can underperform
training without cut guidance, showing that branch-specific cut terms alone
are insufficient when all nodes contribute equally.

\begin{table}[!tbp]
\centering
\caption{Five-seed mean comparison of cut formulations and node reliability.
All non-cut components and optimization settings are fixed.}
\label{tab:app-cut-comparison}
\scriptsize
\setlength{\tabcolsep}{2.2pt}
\renewcommand{\arraystretch}{1.02}
\begin{tabular}{@{}llcccc@{}}
\toprule
Dataset & Objective & ACC & NMI & ARI & F1 \\
\midrule
\multirow{4}{*}{Cora}
& No cut guidance             & 0.6750 & 0.4806 & 0.4180 & 0.6512 \\
& Conventional NCut           & 0.6654 & 0.4933 & 0.4202 & 0.6375 \\
& HNcut, $r_i=1$              & 0.5527 & 0.4119 & 0.2753 & 0.5810 \\
& Full reliability-weighted   & \textbf{0.6944} & \textbf{0.5061} & \textbf{0.4482} & \textbf{0.6718} \\
\midrule
\multirow{4}{*}{CiteSeer}
& No cut guidance             & 0.6286 & 0.3523 & 0.3705 & 0.5830 \\
& Conventional NCut           & 0.6327 & 0.3525 & 0.3914 & 0.5905 \\
& HNcut, $r_i=1$              & 0.5216 & 0.2253 & 0.2243 & 0.4911 \\
& Full reliability-weighted   & \textbf{0.6474} & \textbf{0.3759} & \textbf{0.4016} & \textbf{0.6043} \\
\midrule
\multirow{4}{*}{MovieLens}
& No cut guidance             & 0.8948 & 0.9153 & 0.8565 & 0.8532 \\
& Conventional NCut           & 0.8738 & 0.9166 & 0.8372 & 0.8420 \\
& HNcut, $r_i=1$              & 0.8592 & 0.9093 & 0.8244 & 0.8149 \\
& Full reliability-weighted & \textbf{0.9106} & \textbf{0.9306} & \textbf{0.8734} & \textbf{0.8776} \\
\midrule
\multirow{4}{*}{Flickr}
& No cut guidance             & 0.6454 & 0.4674 & 0.4159 & 0.6282 \\
& Conventional NCut           & 0.6838 & 0.5032 & 0.4523 & 0.6887 \\
& HNcut, $r_i=1$              & 0.6506 & 0.5171 & 0.4279 & 0.6531 \\
& Full reliability-weighted   & \textbf{0.7280} & \textbf{0.5588} & \textbf{0.5048} & \textbf{0.7316} \\
\midrule
\multirow{4}{*}{BlogCatalog}
& No cut guidance             & 0.8212 & 0.6370 & 0.6203 & 0.8237 \\
& Conventional NCut           & 0.6495 & 0.5076 & 0.4660 & 0.6464 \\
& HNcut, $r_i=1$              & 0.7436 & 0.6179 & 0.5825 & 0.7071 \\
& Full reliability-weighted   & \textbf{0.8712} & \textbf{0.7113} & \textbf{0.7190} & \textbf{0.8720} \\
\bottomrule
\end{tabular}
\end{table}

\subsection{Efficiency and Scalability}
\label{app:full-efficiency}
\paragraph{Full-dataset efficiency.}
Tables~\ref{tab:app-bank-efficiency} and~\ref{tab:app-model-efficiency}
separate the offline relation-bank stage from neural training and inference.
Training, inference, and memory entries are medians over three repeated runs,
whereas full-dataset bank construction was measured once because it is a
deterministic and reusable preprocessing stage. All experiments were conducted
on a Linux server equipped with an NVIDIA RTX A4000 GPU with 16 GB of memory,
an Intel Xeon Silver 4210 CPU at 2.20 GHz, and 1.0 TiB of system memory. The
software environment used Python 3.10.20, PyTorch 2.5.1 with CUDA 12.1,
NumPy 2.2.5, SciPy 1.15.3, and scikit-learn 1.7.2.

\begin{table*}[!tb]
\centering
\caption{Dataset scale and one-time relation-bank construction. Bank NNZ is
 the total number of nonzero entries across outgoing and incoming operators.}
\label{tab:app-bank-efficiency}
{\footnotesize
\setlength{\tabcolsep}{4.0pt}
\renewcommand{\arraystretch}{1.00}
\begin{tabular}{lrrrrrrr}
\toprule
Dataset & $|\mathcal U|$ & $|\mathcal V|$ & Edge NNZ & Attr. NNZ
& Build (s) & Bank NNZ & Size (MB) \\
\midrule
Cora        & 1,312 & 789   & 2,314     & 23,813  & 8.87   & 1,343,488 & 11.29 \\
CiteSeer    & 1,237 & 742   & 1,665     & 38,810  & 8.04   & 1,263,632 & 10.75 \\
MovieLens   & 6,040 & 3,883 & 1,000,209 & 18,120  & 193.35 & 6,184,960 & 48.65 \\
Flickr      & 3,785 & 3,295 & 46,541    & 93,743  & 32.05  & 3,875,840 & 33.05 \\
BlogCatalog & 5,196 & 5,196 & 343,486   & 369,435 & 132.13 & 5,320,704 & 42.77 \\
\bottomrule
\end{tabular}}
\end{table*}

\begin{table*}[!tb]
\centering
\caption{Training and inference efficiency of \ourname{}. ``Inference'' is
 the deterministic encoder forward pass and excludes KMeans.}
\label{tab:app-model-efficiency}
{\footnotesize
\setlength{\tabcolsep}{3.7pt}
\renewcommand{\arraystretch}{1.00}
\begin{tabular}{lrrrrrrr}
\toprule
Dataset & Sec./Epoch & Training (s) & Inference (s) & KMeans (s)
& Peak GPU (MB) & Peak CPU (MB) & Parameters \\
\midrule
Cora        & 0.187 & 8.34   & 0.019 & 2.74 & 449.2   & 1,496.5 & 297,605 \\
CiteSeer    & 0.179 & 15.16  & 0.016 & 2.50 & 438.1   & 1,472.3 & 199,173 \\
MovieLens   & 0.755 & 30.22  & 0.070 & 4.97 & 1,746.2 & 1,509.4 & 199,045 \\
Flickr      & 0.514 & 61.75  & 0.047 & 3.76 & 1,131.2 & 1,524.6 & 428,933 \\
BlogCatalog & 0.868 & 104.20 & 0.075 & 3.91 & 2,330.2 & 1,751.9 & 8,551,941 \\
\bottomrule
\end{tabular}}
\end{table*}

Across all five datasets,
the observed Bank NNZ exactly matches the $2Mns$ capacity with $M=4$ relation
profiles and $s=128$ retained relations per row, confirming that the stored
bank grows with sparse row support rather than all $n^2$ target-node pairs.
Even MovieLens, which contains more than one million bipartite interactions,
requires only 48.65 MB for the complete outgoing-and-incoming relation bank;
the other datasets require 10.75--42.77 MB. Bank construction takes
8.04--193.35 seconds and is performed once per dataset.

The online clustering model remains lightweight on the evaluated graphs.
Seconds per epoch range from 0.179 to 0.868, peak GPU memory ranges from
438 MB to 2.33 GB, and peak CPU memory remains below 1.76 GB. Because the
configured epoch budget differs across datasets, seconds per epoch provides a
more meaningful cross-dataset measure of optimization cost than total training
time. Parameter-count differences mainly arise from dataset-specific encoder
input dimensions; in particular, BlogCatalog retains a high-dimensional
attribute input and therefore has a substantially larger first-layer parameter
count. The deterministic encoder forward pass takes at most 0.075 seconds,
whereas the subsequent KMeans step requires 2.50--4.97 seconds and accounts
for most of the final partition-generation time. Complete inference should
therefore be interpreted as the encoder forward pass followed by KMeans,
rather than the encoder time alone. These measurements demonstrate practical
efficiency and moderate memory usage on the evaluated medium-scale graphs,
without implying linear-time bank construction or million-node scalability.

\paragraph{Controlled MovieLens scalability.}
To isolate graph-size effects, we construct nested MovieLens instances with
$n\in\{1000,2000,3000,4000,5000,6040\}$ target nodes while retaining their
incident auxiliary context. All runs use $s=128$, contrastive chunk size
$b_c=512$, 30 epochs, and the same model configuration; the medians of three
runs are reported in Tables~\ref{tab:app-scalability-bank} and
\ref{tab:app-scalability-online}. The $6{,}040$-node instance retains 3,706
incident auxiliary nodes rather than all 3,883 indexed nodes, and its build
time is therefore not directly identical to the separate full-dataset
measurement above.

\begin{table}[!tbp]
\centering
\caption{Controlled MovieLens scaling of graph size and offline
relation-bank construction. All times are medians of three runs.}
\label{tab:app-scalability-bank}
\footnotesize
\setlength{\tabcolsep}{2.5pt}
\renewcommand{\arraystretch}{1.02}
\begin{tabular*}{\columnwidth}{@{\extracolsep{\fill}}rrrrr@{}}
\toprule
$|\mathcal U|$ & $|\mathcal V|$ & Edge NNZ & Build (s) & Bank MB \\
\midrule
1,000 & 3,416 & 174,065   & 9.17   & 7.77  \\
2,000 & 3,558 & 338,676   & 24.10  & 15.64 \\
3,000 & 3,638 & 496,994   & 51.17  & 23.59 \\
4,000 & 3,668 & 666,623   & 90.61  & 31.72 \\
5,000 & 3,691 & 830,953   & 137.60 & 39.94 \\
6,040 & 3,706 & 1,000,209 & 210.82 & 48.65 \\
\bottomrule
\end{tabular*}
\end{table}

\begin{table}[!tbp]
\centering
\caption{Controlled MovieLens scaling of online optimization, inference, and
GPU memory. All entries are medians of three runs.}
\label{tab:app-scalability-online}
\footnotesize
\setlength{\tabcolsep}{1.5pt}
\renewcommand{\arraystretch}{1.02}
\begin{tabular*}{\columnwidth}{@{\extracolsep{\fill}}rrrrrr@{}}
\toprule
$|\mathcal U|$ & Sec./Ep. & Train & Infer. & KMeans & GPU MB \\
\midrule
1,000 & 0.120 & 4.34  & 0.016 & 2.67 & 297.3 \\
2,000 & 0.209 & 6.96  & 0.018 & 3.19 & 590.3 \\
3,000 & 0.339 & 10.62 & 0.038 & 3.79 & 873.8 \\
4,000 & 0.443 & 13.84 & 0.049 & 4.09 & 1,151.4 \\
5,000 & 0.615 & 18.65 & 0.058 & 4.41 & 1,439.2 \\
6,040 & 0.802 & 23.91 & 0.063 & 4.74 & 1,745.9 \\
\bottomrule
\end{tabular*}
\end{table}

From 1,000 to 6,040 target nodes, Bank NNZ grows by the same factor as $n$,
bank storage by approximately $6.26\times$, and peak GPU memory by
$5.87\times$, consistent with the $\mathcal O(Mns)$ storage and chunked
contrastive-memory analysis. Seconds per epoch increase from 0.120 to 0.802,
while deterministic inference remains below 0.07 seconds. Relation-bank
construction rises from 9.17 to 210.82 seconds with an empirical exponent of
approximately 1.75, identifying all-source diffusion as the principal scaling
bottleneck. The experiment therefore supports near-linear sparse storage and
practical online optimization over the measured range, but not a linear-time
complete pipeline; the fitted exponents are empirical rather than asymptotic
guarantees.

\section{Missing Proofs}
\label{app:proofs}
This section provides the full proofs of the validity and propagation-range
result cited as Proposition~D.1 in the paper and of the branch-aware
normalized-cut connection stated as Theorem~1.

\subsection{Validity and Propagation Range}
\label{app:proof-validity}
\stitle{Proposition D.1.}
Assume that $\mathbf P_s$ and $\mathbf P_a$ are row-stochastic. For
$\beta\in[0,1]$ and $\alpha\in(0,1)$, define the mixed transition and diffusion in Eq.~\eqref{eq:app-diffusion-definition}:
\begin{equation}
\label{eq:app-diffusion-definition}
\mathbf P_\beta=(1-\beta)\mathbf P_s+\beta\mathbf P_a,
\qquad
\mathbf M_{\alpha,\beta}
=\alpha\sum_{\ell=0}^{\infty}(1-\alpha)^\ell\mathbf P_\beta^\ell.
\end{equation}
Then $\mathbf M_{\alpha,\beta}$ is well-defined, nonnegative, and
row-stochastic. It is the unique solution of the fixed-point relation in Eq.~\eqref{eq:app-diffusion-fixed-point}:
\begin{equation}
\label{eq:app-diffusion-fixed-point}
\mathbf M_{\alpha,\beta}
=\alpha\mathbf I+(1-\alpha)\mathbf M_{\alpha,\beta}\mathbf P_\beta.
\end{equation}
The expected propagation length is $(1-\alpha)/\alpha$.

\stitle{Proof.}
Because both base transitions are row-stochastic, their convex combination isT
nonnegative and satisfies $\mathbf P_\beta\mathbf 1=\mathbf 1$. Hence
$\|\mathbf P_\beta\|_\infty=1$ and
$\|(1-\alpha)\mathbf P_\beta\|_\infty=1-\alpha<1$. The Neumann series
therefore converges absolutely and yields the closed form in Eq.~\eqref{eq:app-diffusion-closed-form}:
\begin{equation}
\label{eq:app-diffusion-closed-form}
\mathbf M_{\alpha,\beta}
=\alpha[\mathbf I-(1-\alpha)\mathbf P_\beta]^{-1}.
\end{equation}
Every term in the series is nonnegative. Moreover, Eq.~\eqref{eq:app-row-stochasticity} verifies row stochasticity:
\begin{equation}
\label{eq:app-row-stochasticity}
\mathbf M_{\alpha,\beta}\mathbf 1
=\alpha\sum_{\ell=0}^{\infty}(1-\alpha)^\ell\mathbf 1
=\mathbf 1.
\end{equation}
which proves row stochasticity. Multiplication by
$\mathbf I-(1-\alpha)\mathbf P_\beta$ gives the fixed-point equation. If
$\mathbf M_1$ and $\mathbf M_2$ are two solutions, their difference
$\mathbf E$ satisfies
$\mathbf E=(1-\alpha)\mathbf E\mathbf P_\beta$, and therefore
$\|\mathbf E\|_\infty\le(1-\alpha)\|\mathbf E\|_\infty$. Since
$\alpha>0$, this is possible only for $\mathbf E=\mathbf 0$, proving
uniqueness.

Finally, $\alpha(1-\alpha)^\ell$ is the probability that the walk makes
exactly $\ell$ transitions before restart termination. The expected number of
transitions is therefore given by Eq.~\eqref{eq:app-expected-range}:
\begin{equation}
\label{eq:app-expected-range}
\sum_{\ell=0}^{\infty}\ell\alpha(1-\alpha)^\ell
=\frac{1-\alpha}{\alpha}.
\end{equation}

\subsection{Proof of Theorem 1}
\label{app:proof-theorem1}
\stitle{Theorem 1 (restated).}
Let $\mathbf H\in\{0,1\}^{n\times K}$ be a hard cluster-indicator matrix
with nonzero cluster volumes. If $r_i=1$ for every node and
$\epsilon\rightarrow0$, then, for each $g\in\{a,s\}$, the identity in Eq.~\eqref{eq:app-ncut-identity} holds:
\begin{equation}
\label{eq:app-ncut-identity}
K-\Phi_g(\mathbf H,\mathbf 1)
=\operatorname{NCut}_{\mathbf A^g}(\mathcal C).
\end{equation}
Consequently, the proposed objective reduces to a weighted sum of the
attribute- and structure-aware normalized cuts.

\stitle{Proof.}
Fix one evidence branch $g\in\{a,s\}$. Under $r_i=1$, the reliability matrix
is $\mathbf R=\mathbf I$ and hence the weighted assignment is
$\widetilde{\mathbf H}=\mathbf H$. Let $\mathbf h_k$ denote the $k$-th
column of $\mathbf H$, which is the indicator vector of cluster
$\mathcal C_k$. Because every node belongs to exactly one cluster, the volume matrix has the form in Eq.~\eqref{eq:app-cluster-volume-matrix}:
\begin{equation}
\label{eq:app-cluster-volume-matrix}
\mathbf H^\top\mathbf D^g\mathbf H
=\operatorname{diag}\!\left(
\operatorname{vol}_g(\mathcal C_1),\ldots,
\operatorname{vol}_g(\mathcal C_K)
\right).
\end{equation}
Here,
$\operatorname{vol}_g(\mathcal C_k)=\mathbf h_k^\top\mathbf D^g\mathbf h_k$.
All cluster volumes are positive by assumption, so this diagonal matrix is
invertible. Moreover, the cluster-association entries are given by Eq.~\eqref{eq:app-cluster-association}:
\begin{equation}
\label{eq:app-cluster-association}
\left(\mathbf H^\top\mathbf A^g\mathbf H\right)_{k\ell}
=\mathbf h_k^\top\mathbf A^g\mathbf h_\ell
=\operatorname{assoc}_g(\mathcal C_k,\mathcal C_\ell).
\end{equation}
The matrix $\mathbf H^\top\mathbf A^g\mathbf H$ need not be diagonal; its
off-diagonal entries record cross-cluster association. However, multiplication
by the diagonal inverse volume matrix followed by the trace selects only the
within-cluster diagonal terms. Therefore, using continuity as
$\epsilon\rightarrow0$, Eq.~\eqref{eq:app-normalized-association-hard} follows:
\begin{equation}
\label{eq:app-normalized-association-hard}
\begin{aligned}
\Phi_g(\mathbf H,\mathbf 1)
&=\lim_{\epsilon\to0}
\operatorname{Tr}\!\left[
\mathbf H^\top\mathbf A^g\mathbf H
\left(\mathbf H^\top\mathbf D^g\mathbf H
+\epsilon\mathbf I\right)^{-1}
\right]\\
&=\sum_{k=1}^{K}
\frac{\operatorname{assoc}_g(\mathcal C_k,\mathcal C_k)}
{\operatorname{vol}_g(\mathcal C_k)}.
\end{aligned}
\end{equation}
Because $\mathbf A^g$ is nonnegative and symmetric, the volume of each cluster
splits into internal and boundary association as in Eq.~\eqref{eq:app-volume-decomposition}:
\begin{equation}
\label{eq:app-volume-decomposition}
\operatorname{vol}_g(\mathcal C_k)
=\operatorname{assoc}_g(\mathcal C_k,\mathcal C_k)
+\operatorname{cut}_g(\mathcal C_k,\overline{\mathcal C}_k).
\end{equation}
Consequently, Eq.~\eqref{eq:app-ncut-derivation} recovers the normalized-cut expression:
\begin{equation}
\label{eq:app-ncut-derivation}
\begin{aligned}
K-\Phi_g(\mathbf H,\mathbf 1)
&=\sum_{k=1}^{K}\left(
1-\frac{\operatorname{assoc}_g(\mathcal C_k,\mathcal C_k)}
{\operatorname{vol}_g(\mathcal C_k)}\right)\\
&=\sum_{k=1}^{K}
\frac{\operatorname{cut}_g(\mathcal C_k,\overline{\mathcal C}_k)}
{\operatorname{vol}_g(\mathcal C_k)}\\
&=\operatorname{NCut}_{\mathbf A^g}(\mathcal C).
\end{aligned}
\end{equation}
Applying the identity to $g=a$ and $g=s$, and using
$\omega_a+\omega_s=1$, gives the branch-aware objective in Eq.~\eqref{eq:app-branch-aware-ncut}:
\begin{equation}
\label{eq:app-branch-aware-ncut}
\mathcal L_{\mathrm{hncut}}
=\omega_a\operatorname{NCut}_{\mathbf A^a}(\mathcal C)
+\omega_s\operatorname{NCut}_{\mathbf A^s}(\mathcal C).
\end{equation}
Thus, the proposed loss exactly recovers branch-aware normalized cut in the
hard-assignment, uniform-reliability limit. Replacing $\mathbf H$ with the
row-stochastic soft assignment $\mathbf Q$ provides a differentiable
relaxation, while $\mathbf R^{1/2}$ introduces node-specific reliability
weights without changing the limiting identity above.

\bibliography{aaai2027}
\end{document}